%% file: main.tex
\PassOptionsToPackage{table}{xcolor}
\documentclass[10pt,twocolumn,letterpaper]{article}

\usepackage[pagenumbers]{cvpr}      % To produce the REVIEW version
\usepackage{url}
\usepackage{amsmath}   % Equations, align, cases, matrices
\usepackage{amssymb}   % Extra mathematical symbols
\usepackage{amsfonts}  % Blackboard-bold and additional fonts
\usepackage{mathtools} % Extensions and fixes for amsmath
\usepackage{bm}        % Bold mathematical symbols
\usepackage{physics}     % Derivatives, norms, bra-ket notation
\usepackage{siunitx}     % Units and numerical formatting
\usepackage{mathrsfs}    % Script math fonts, e.g. \mathscr{L}
\usepackage{fvextra}
\usepackage{framed}
\usepackage[table]{xcolor}
\usepackage{algorithm}
\usepackage{xcolor-material}
\usepackage{wrapfig}
\usepackage{natbib}
\usepackage{algorithm}
\usepackage{algpseudocode}
\usepackage{tikz}
\usepackage{multirow}
\usepackage{graphicx}
\usepackage{amsthm}
\usepackage{tabularx}
\usepackage{xcolor}
\usepackage{booktabs}
\usepackage{algorithm}
\usepackage{algpseudocode}
\usepackage{array}
\usepackage{graphicx}
\usepackage{tikz}
\usepackage{cuted}
\usepackage{caption}   % needed for \captionof
\usetikzlibrary{arrows.meta,positioning,calc}

\input{preamble}
\definecolor{cvprblue}{rgb}{0.21,0.49,0.74}
\usepackage[pagebackref,breaklinks,colorlinks,allcolors=cvprblue]{hyperref}

\def\confName{CVPR}
\def\confYear{2027}

\title{VALID: Validation Aware Leaf Influence-weighted Data Mixing for Physical AI Fine-tuning}

\author{
Anjali Parashar$^{1}$ \quad
Apoorva Sharma$^{2}$ \quad
Heng Yang$^{2,3}$ \quad
Wenhao Ding$^{2}$ \quad
Zheng Lian$^{2}$\\
Chenyu Zhang$^{1}$ \quad
Boris Ivanovic$^{2}$ \quad
Chuchu Fan$^{1}$ \quad
Marco Pavone$^{2,4}$ \quad
Rachel Luo$^{2}$\\[0.5em]
$^{1}$MIT LIDS \quad
$^{2}$NVIDIA \quad
$^{3}$Harvard University \quad
$^{4}$Stanford University \\
{\small\url{https://valid-data-mixing.github.io}}
}

\begin{document}
\maketitle

\definecolor{globalcolor}{HTML}{7570B3}
\definecolor{attrcolor}{HTML}{1B9E77}
\definecolor{leafcolor}{HTML}{D95F02}

% \begin{figure*}
\begin{strip}

    \centering
    \includegraphics[width=\textwidth]
    {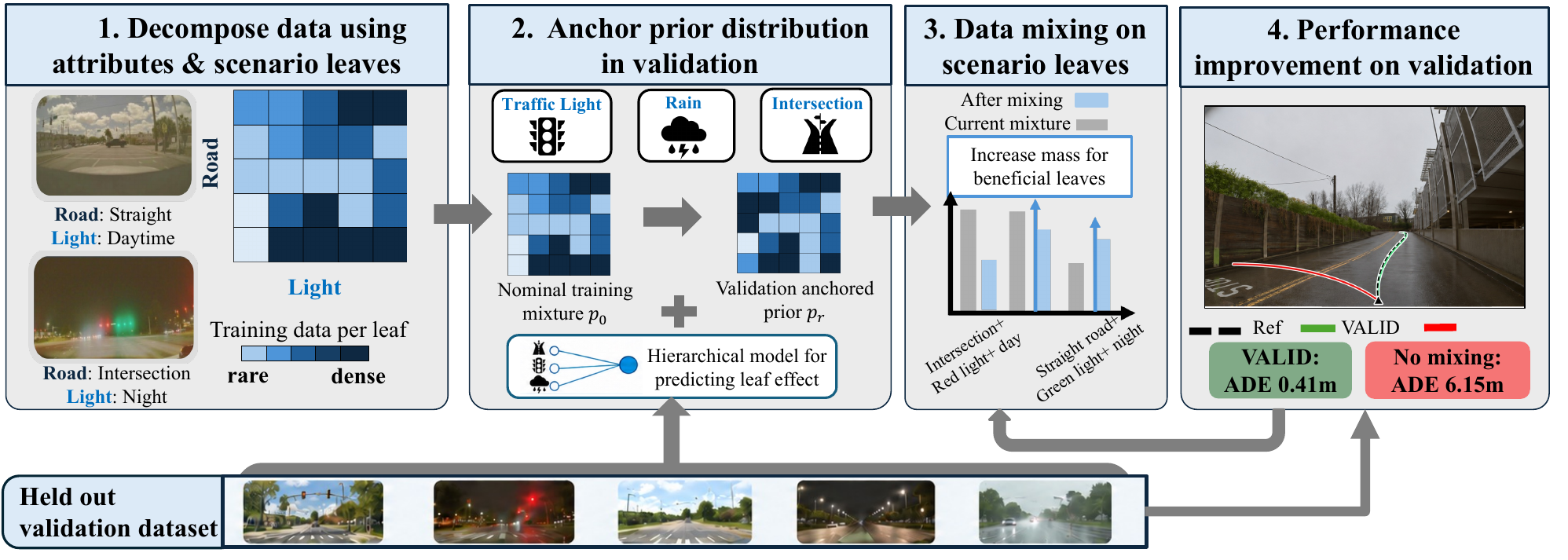}
    \captionof{figure}{\textbf{Overview of VALID.} Scenario axes (road, light, etc.) with specific attributes combine to form \textit{leaves}; the finest mixing unit. We address data imbalance and limited hypergradient budget via a validation-oriented prior and a hierarchical Bayesian model that shares influence estimates across leaves, then combine both to propose efficient leaf-distribution mixtures for downstream deployment.}
    \label{fig:overview}
% \end{figure*}
\end{strip}

\input{sec/0_abstract}    
\input{sec/1_intro}

\input{sec/2_related_works}
\input{sec/3_methodology}

\input{sec/4_experimental_setup}

{
    \small
    \bibliographystyle{ieeenat_fullname}
    \bibliography{main}
}
\clearpage
\appendix
\input{sec/appendix2}

\end{document}

%% file: sec/0_abstract.tex
\begin{abstract}
Physical AI foundation models need to be fine-tuned for deployment scenarios that may be underrepresented in training data. This can be done by data mixing, which adjusts sampling rates to improve validation performance. Existing methods reweight fixed sources, overlooking fine-grained operational diversity within each source.
We propose VALID, \textbf{V}alidation-\textbf{A}ware \textbf{L}eaf \textbf{I}nfluence-weighted \textbf{D}ata mixing, which groups examples into \textit{scenario leaves} based on operational scenario attributes such as road topology, traffic, lighting conditions, etc. These fine-grained units enable targeted mixing but create a sparse influence-estimation problem. VALID addresses this through a hierarchical Bayesian model that uses shared attributes to estimate influence of scenarios for deployment with fewer measurements, while a validation-anchored prior increases exposure to target-relevant leaves. Together, these components guide KL-regularized mirror descent to refine the training mixture under a limited influence-estimation budget. Across three fine-tuning tasks in robotic manipulation and autonomous driving, VALID improves validation performance by up to 46\% over no mixing and generalizes across tasks.

\end{abstract}

%% file: sec/1_intro.tex
\section{Introduction}
\label{sec:intro}
Physical AI foundation models must reason and act across diverse physical situations \citep{wang2025alpamayo,ji2025robobrain,zitkovich2023rt2,driess2023palm,intelligence2025pi}. This can be done by fine-tuning existing VLMs and VLAs to downstream tasks \citep{wang2025alpamayo, ji2025robobrain, intelligence2025pi}, but requires costly real-world data and substantial compute. Standard fine-tuning may provide insufficient exposure to rare or difficult scenarios, while training directly on deployment tasks risks overfitting \citep{sagawa2020groupdro,kumar2022finetuning}. The central problem is thus not merely to train on more data, but to decide \emph{which physical situations should receive higher training exposure} so that a model improves on the capabilities required for deployment.

This allocation problem is addressed through \textit{data mixing}, by optimizing the training distribution against a downstream validation objective \citep{chen2025aioli,ye2025data}. In LLM finetuning, training corpora often combine domain-specific datasets from distinct sources, such as Wikipedia and MetaMathQA \citep{gualdoni2026dynamics}, which provide convenient mixing units \citep{chen2025aioli,ye2025data,gualdoni2026dynamics}. Estimating these units' downstream influence requires costly gradient computations or probing, but the small number of domains makes this estimation tractable \citep{gualdoni2026dynamics}.

On the other hand, physical-AI corpora often comprise one or a few sources, each spanning diverse operating conditions \citep{ji2025robobrain,liu2023libero,nvidia_physicalai_av}. Therefore mixing units or domains are not available by default. As a solution, works such as MOSAIC \citep{dimlioglu2026scaling} create mixing units by clustering data based on semantic scene descriptions  and fit cluster-specific scaling laws to predict downstream utility gains. However, its pilot training and evaluation runs require costly computation, potentially imposing substantial overhead. Alternately, fine-grained data selection approaches estimate exhaustive gradient-based influence across candidate demonstrations \citep{agia2025cupid,dass2026datamil}, which can become prohibitively expensive for larger VLMs and fine-tuning datasets. This motivates sharing information across related scenarios under a limited estimation budget.

Drawing on ontology-based representations \citep{bagschik2018ontology,scholtes20216}, we characterize each data point using interpretable attributes such as road topology, weather, etc., whose observed joint signature defines an atomic \emph{scenario leaf}, for example, a rainy intersection scenario (\cref{fig:overview}) in a driving dataset. Crucially, leaves share reusable attributes, enabling source-agnostic control over semantically related examples. A rare rainy-intersection scenario may share its road layout with common clear-weather intersections and its weather with rainy straight-road scenes. Learning how these shared attributes relate to training usefulness enables finegrained prediction without extensive measurements for every leaf. Such sharing is essential because leaf frequencies are highly imbalanced. Common combinations dominate, while rare, potentially consequential scenarios receive little exposure.

 Our goal is to infer an effective training distribution over a large, imbalanced scenario space under a fixed validation-feedback budget. Although validation specifies the desired capabilities, the training scenarios that best develop them may differ. Directly training on a small validation set can therefore sacrifice broader capabilities. As a solution, we introduce \textbf{VALID:} \emph{\textbf{V}alidation \textbf{A}ware \textbf{L}eaf \textbf{I}nfluence-weighted \textbf{D}ata mixing}, which softly anchors training toward validation-relevant leaves while preserving broad corpus coverage, then refines this allocation using validation-directed hypergradients measuring the local effect of upweighting training data on downstream loss \citep{chen2026influence,agia2025cupid,koh2017understanding}. When reliable measurements for every leaf exceed the budget, VALID optionally predicts leaf-level influence through a hierarchical Bayesian model that shares information across scenario primitives. Together, these mechanisms enable stable, validation-aware mixing without prespecified partitions or importance weights. To summarize:

\begin{itemize}
\item We formulate validation-aware data mixing for Physical AI as optimization over semantic scenario-leaf distribution, connecting heterogeneous training scenarios to a downstream validation set.

\item We introduce a validation-oriented mixing prior for efficient sampling of validation oriented leaves, and a hierarchical Bayesian model that predicts validation-directed hypergradients under a limited estimation budget by sharing information across scenario primitives, including sparsely observed leaves.

\item We demonstrate the efficiency of our overall procedure on three applications consisting of VLM and VLA finetuning in robotic manipulation and autonomous driving. 

\end{itemize}

\begin{figure}
    \centering
    \includegraphics[width=\linewidth]{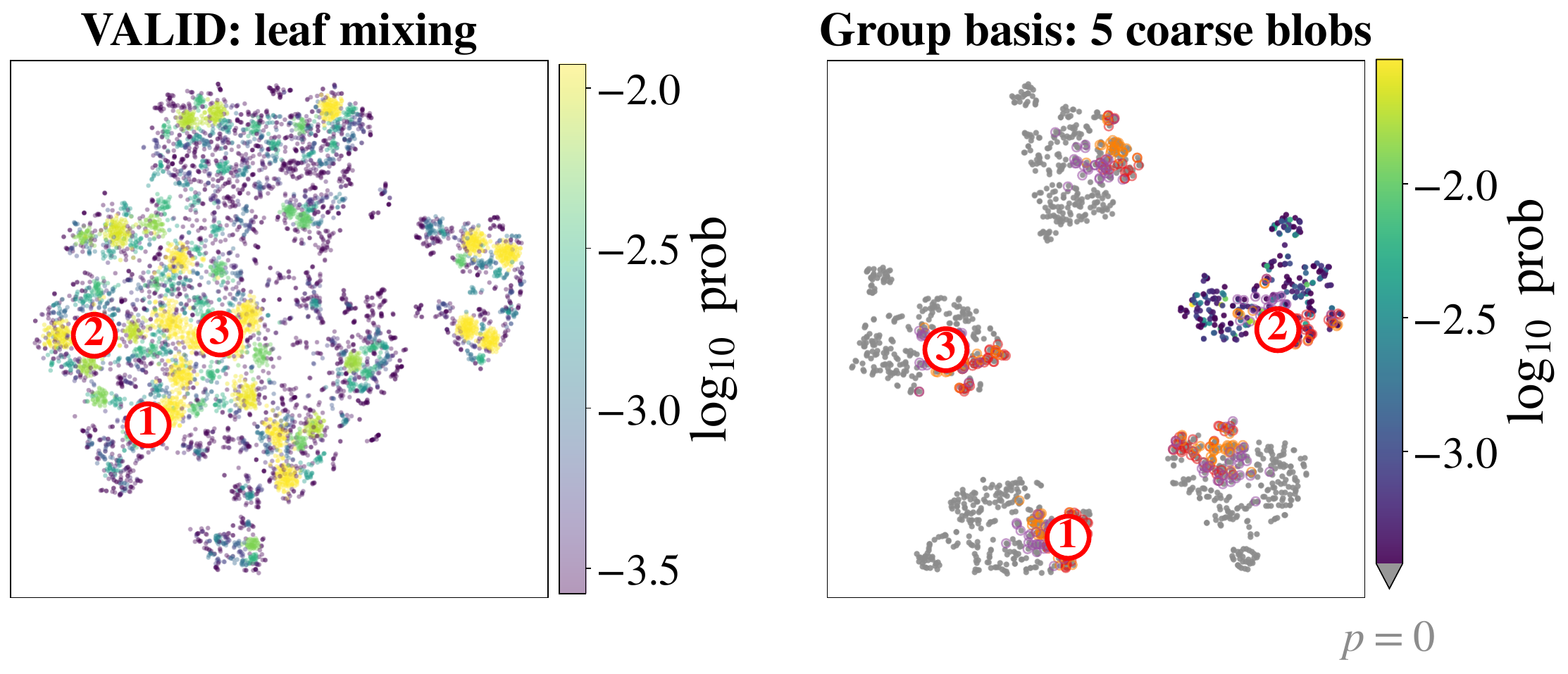}
    \caption{\textbf{Leaf vs.\ group-based mixing for Cosmos-Reason 2B on PhysicalAI-AV.} t-SNE plots of leaf space show that group-based mixing assigns zero probability to several validation-critical scenarios that VALID upweights, consistent with poorer deployment performance of \textsf{DynaMiCS} (\cref{tab:driving}).}
    \label{fig:introfig}
\end{figure}

%% file: sec/2_related_works.tex
\section{Related Works}
\label{sec:related-works}

We discuss key related works below. \cref{app:related-works} provides detailed discussion and \cref{tab:scoping} categorizes the key works based on several assumptions. 

\paragraph{Static \& dynamic data mixing.}
Prior works optimize mixture weights over fixed, typically coarse data domains \citep{chen2025aioli,xie2023doremi,gualdoni2026dynamics,xie2026mad,dimlioglu2026scaling}. Some estimate validation gains through data scaling laws \citep{ye2025data,chen2025aioli,dimlioglu2026scaling} or probing \citep{gualdoni2026dynamics}, while others use gradient based influence \citep{das2026less,thakkar2023self,li2026evoselect}, as explored in our framework. Fitting domain-specific scaling laws requires costly pilot runs (\cref{app:extension}), and coarse domain based mixing can easily collapse on one of the domains (\cref{fig:introfig}). We instead use semantically distinct scenario leaves as fine-grained mixing units, with hierarchical modeling sharing information across leaves to  estimate influence under a limited measurement budget.
\paragraph{Data mixing for robotics and physical AI.}
Data composition is increasingly studied in robot learning and autonomous driving. ReMix \citep{hejna2025remix} learns domain weights through distributionally robust optimization to improve worst-case performance across robotic data domains. For autonomous driving, MOSAIC \citep{dimlioglu2026scaling} fits domain-specific scaling laws and iteratively allocates data to maximize predicted evaluation gains. AutoScale \citep{ruan2026autoscale} dynamically adjusts real--synthetic mixtures using closed-loop evaluation feedback, learned scene representations, and cluster-level reweighting and retrieval. These works optimize allocation over data domains or scene clusters. Our approach instead represents scenarios through interpretable attribute combinations and uses hierarchical Bayesian estimates of validation-directed effects to support fine-grained mixing under sparse influence measurements.

\paragraph{Influence estimation.} Several works have explored the utility of gradient based influence for downstream analysis \citep{agia2025cupid,chen2022gradtail,dass2026datamil,yu2024mates,thakkar2023self}. Influence estimation for the entire dataset is feasible for smaller networks and datasets, but can remain substantially costly for large scale applications considered in this work. As a solution, we use a hierarchical Bayesian model over the leaf space to predict influence of unobserved data by exploiting learnt semantic information. 

% Since estimation of influence functions for large amount of training data in an adaptive context can become prohibitively expensive, some works have approached learning estimators for influence functions as proxy indicators for data mixing \citep{xia2024less,chen2026influence,li2026evoselect}. In this work, we use calibrated mini-batch influence estimation learnt using a hierarchical Bayesian model to guide the data mixing pipeline, as proxy influence estimators \citep{gualdoni2026dynamics} can be noisy and unreliable for physical AI applications. 

%% file: sec/3_methodology.tex
\section{Problem Setup}\label{sec:problem-setup}

We consider fine-tuning a vision-language model (VLM) or vision-language-action (VLA) model, with parameters
$\theta\in\mathbb{R}^{d}$ on a training dataset
$
D_{\mathrm{tr}}={(x_i,y_i)}_{i=1}^{D},
$
where $x_i\in\mathcal X$ denotes a vision-based input and $y_i$
denotes a potentially structured multimodal target, such as a natural-language
reasoning trace together with an ego-motion trajectory. Let
$
L_i(\theta)
:=
L_{\mathrm{tr}}(f_\theta(x_i),y_i)
$
denote the training loss associated with example $i$. 
% We assume access to a validation dataset $D_{\mathrm{val}} = (x'_j,y'_j)_{j=1}^K$, with an associated validation loss $
% L(\theta)
% :=
% L((f_\theta(x'_j),y'_j)_{j=1}^K)
% $. Our objective is to perform data mixing on different domains defined on $
% D_{\mathrm{tr}}$ to minimize $L(\theta)$. 

\paragraph{Scenario leaves.}
Each training example is annotated by a set of categorical scenario attributes,
such as road topology, traffic controls, weather, ego behavior, and
surrounding-agent behavior.  Let $c_a(i) \in \{1,\dots,M_a\}$,
denote the value of attribute $a\in\{1,\ldots,A\}$ for the $i^{\text{th}}$ training clip with $M_a$ possible candidates. We define a \emph{scenario leaf}  as
the observed joint signature $z_i = \big(c_1(i),\ldots,c_A(i)\big)\in\mathcal{Z}$, where $\mathcal{Z}$ contains leaf signatures present in $D_{\mathrm{tr}}$. Therefore, a leaf is the finest available semantic unit of
reweighting; it does not require treating each original data source as a
separate domain. 
% and organizes data across different sources using a common semantic signature.
Let $r(i\mid z)$ denote a fixed within-leaf sampling distribution, e.g.,
uniform over clips in leaf $z$. A data mixture
$p\in\Delta^{|\mathcal{Z}|}$ specifies the probability of sampling each leaf,
inducing the training distribution for $i^{\mathrm{th}}$ clip as $p_{\mathrm{tr}}(i) = p_{z_i}\, r(i\mid z_i)$. 
% \begin{equation}
%     p_{\mathrm{tr}}(i) = p_{z_i}\, r(i\mid z_i).
%     \label{eq:leaf_sampling_distribution}
% \end{equation}

Thus, data mixing over the distribution of leaves controls how training compute is allocated
\emph{between} semantically distinct leaves, while preserving the reference
composition \emph{within} each leaf. The validation dataset $D_{\mathrm{val}}$ defines a validation distribution over leaves  as $p_{\mathrm{val,l}}$.  We use VLM based VQA to annotate the training dataset offline to generate attributes and leaves (\cref{app:taxonomy,fig:vqa-demo}). 

\paragraph{Finite-horizon mixture optimization.} Mixture optimization, or data mixing, pertains to optimizing a training mixture that minimizes the validation loss while also minimizing training objective \citep{chen2025aioli}. For data mixing at the $t^{\mathrm{th}}$ mixing stage, we frame data mixing as an optimization problem of the form:
% Let $\xi_t=(\theta_t,s_t)$ collect model parameters and optimizer state at
% step $t$, where $s_t$ includes quantities such as momentum and adaptive
% learning-rate statistics. Starting from $\xi_0$, training for $T$ optimizer
% steps under mixture $p$ follows
%     $\xi_{t+1}
%     =
%     \mathcal{U}_t\big(\xi_t;\pi_p\big)$,
%      for $t=0,\ldots,T-1$
% where $\mathcal{U}_t$ denotes one stochastic optimizer update using examples
% drawn from ~\cref{eq:leaf_sampling_distribution}. We seek a mixture that
% minimizes a fixed evidence-bank objective after this finite training horizon:

% \begin{equation}
% \begin{aligned}
% \min_{p\in\Delta^{|\mathcal{Z}|}}\;&
% L_{\mathrm{val}}\bigl(\theta_{t,T}(p);D_{\mathrm{val}}\bigr)
% \\[-2pt]
% &+\eta^{-1}\mathrm{KL}(p\|p_t)
% \\[3pt]
% \text{s.t.}\quad&
% \theta_{t,0}(p)=\theta_t,
% \\
% &\theta_{t,s+1}(p)=\theta_{t,s}(p)
% \\[-2pt]
% &\qquad-\alpha_s\nabla_{\theta}
% L_{\mathrm{tr}}\bigl(\theta_{t,s}(p),p\bigr),
% \\[-2pt]
% & s=0,\ldots,T-1.
% \end{aligned}
% \label{eq:finite_horizon_leaf_problem}
% \end{equation}
\begin{equation}
\begin{aligned}
    \min_{p\in\Delta^{|\mathcal{Z}|}}
    \qquad &
    J(p) 
    :=
    L_{\mathrm{val}}\big(\theta_{t,T}(p);D_{\mathrm{val}}\big) +\frac{1}{\eta}\mathrm{KL}(p\|p_r)
    \\
    % \text{subject to}
    % \qquad &
    % \xi_{t+1}
    % =
    % \mathcal{U}_t\big(\xi_t;\pi_p\big),
    % \qquad t=0,\ldots,T-1,
    \text{s.t.}
    \quad &
    \theta_{t,0} = \theta_t \\
    \quad &
    \theta_{t,s+1}(p)
    =
    \theta_{t,s}(p)
    -\alpha_s\nabla L_{\mathrm{tr}}(\theta_{t,s}(p),p). 
    % \qquad t=0,\ldots,T-1,
    % \\
    % &
    % M_r\big(\theta_T(p);D_{\mathrm{ev}}\big)
    % \leq \tau_r,
    % \qquad r\in\mathcal{R}.
    \label{eq:finite_horizon_leaf_problem}
\end{aligned}
\end{equation}
Here, $p$ is a distribution over scenario leaves with an initial value $p_0$ using the natural sampling probability of leaves in training data. Variable $s=0,\dots,T-1$ denotes optimizer steps for a fixed mixture $p$ and $\alpha_s$ denotes the learning rate. The KL term regularizes the mixture w.r.t base mixture $p_r$ with a regularization term $\eta> 0$. 
\begin{figure}
    \centering
    \includegraphics[width=\linewidth]{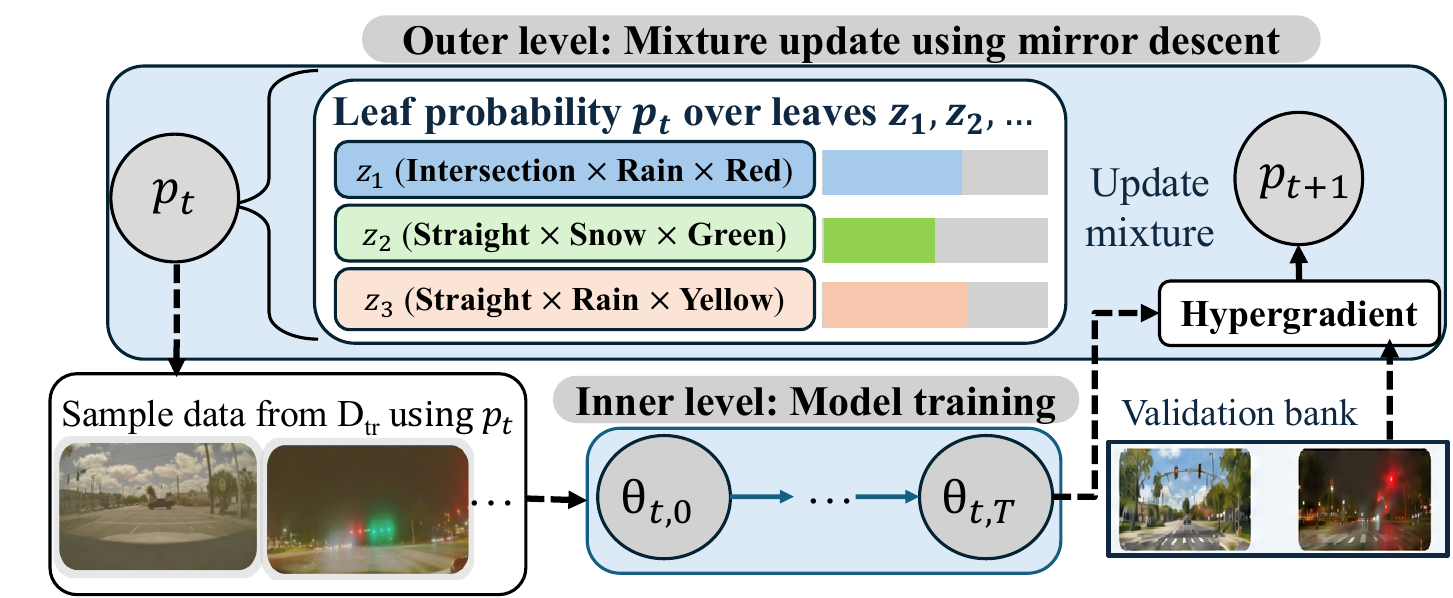}
    \caption{Overview of data mixing as optimization over scenario leaves in our proposed setup (\cref{sec:problem-setup}).}
    \label{fig:optimization-overview}
\end{figure}
We approach \cref{eq:finite_horizon_leaf_problem} through sequential mirror-descent updates that shift the mixture $p_t$ toward a mixture optimized for validation performance \citep{chen2025aioli}. For each training example $i$, we measure a validation-directed hypergradient $h_i$, the local change in $J$ from infinitesimally upweighting $i$ during training. Following \citep{fan2023doge, agia2025cupid}, we use a gradient based influence evaluated at the current model checkpoint, $h_i = -\langle \nabla_{\theta} L_{\mathrm{val}}(\theta), \nabla_{\theta} L_i(\theta)  \rangle|_{\theta = \theta_{t,0}}$.  
We reuse the gradient of the mean validation loss to score candidate training gradients, estimating each candidate's validation influence $h_i$. These example-level scores are then used to estimate the average influence of each leaf as $\mu_z=\mathbb{E}_{i\sim p}[h_i]$.

Estimating $\mu_z$ for a large model or a large dataset can be expensive, hence we optionally assume a budget $B$ for number of hypergradients sampled before mixing. Sampled hypergradients lead to leaf-effect estimates $\hat{\mu}_z$. Given an estimate $\hat{\mu}_z$ for leaf $z$, local approximation to \cref{eq:finite_horizon_leaf_problem} results in a solution:
% Here, $ t = 0,\ldots,T-1$. In Physical AI applications, $p$ denotes a distribution of leaves. \cref{eq:finite_horizon_leaf_problem} can be solved using mirror-descent update rule to gradually and sequentially orient the prior distribution to a targeted mixture suitable for optimal validation performance \citep{chen2025aioli}. 
% For each training example $i$, we measure validation-directed
% hypergradient $\nabla_p J_T$, denoting the local change in $\mathcal{J}$ caused by infinitesimally
% upweighting $i$ in training. The corresponding
% leaf effect is $\mu_z
%     =
%     \mathbb{E}_{i\sim r(\cdot\mid z)}[h_i].$
% Given an estimate $\hat{\mu}_z$ for every leaf, we update the sampling
% weights by KL-regularized mirror descent with respect to a prior distribution $p_r$. This provides a local approximation to the bilevel optimization problem in \cref{eq:finite_horizon_leaf_problem}:
\begin{equation}
    p_{t+1}
    =
    \arg\min_{p\in\Delta^{|\mathcal{Z}|}}
    \left\{
        \sum_{z\in\mathcal{Z}} p_z\hat{\mu}_z
        +
        \frac{1}{\eta}
        \mathrm{KL}(p\Vert p_r)
    \right\}.
    \label{eq:leaf_mirror_descent}
\end{equation}
The closed-form solution to the above problem is given by:
\begin{equation}\label{eq:p-MD}
    p_{t+1,z}
    =
    \frac{
        p_{r,z}\exp(-\eta\hat{\mu}_z)
    }{
        \sum_{z'\in\mathcal{Z}}
        p_{r,z'}\exp(-\eta\hat{\mu}_{z'})
    }.
\end{equation}
\cref{fig:optimization-overview} illustrates how leaf sampling probabilities $p_t$ interact with model training. Solving \cref{eq:p-MD} faces a key challenge: the prior $p_r$ is typically the previous round's distribution $p_t$, initialized to $p_0$. Budget-limited hypergradient estimation under $p_0$ may undersample rare, validation-critical leaves, producing inaccurate estimates. The next two sections address this through complementary mechanisms: (1) predicting leaf effects $\hat{\mu}_z$ from budget-limited measurements and (2) incorporating validation information into $p_r$ to increase exposure to validation-critical leaves.

\section{Hierarchical Bayesian modeling for predictive estimation of Leaf Effects}\label{sec:bayes-model}
\begin{figure}
    \vspace{-20pt}
    \centering
    \includegraphics[width=\linewidth]{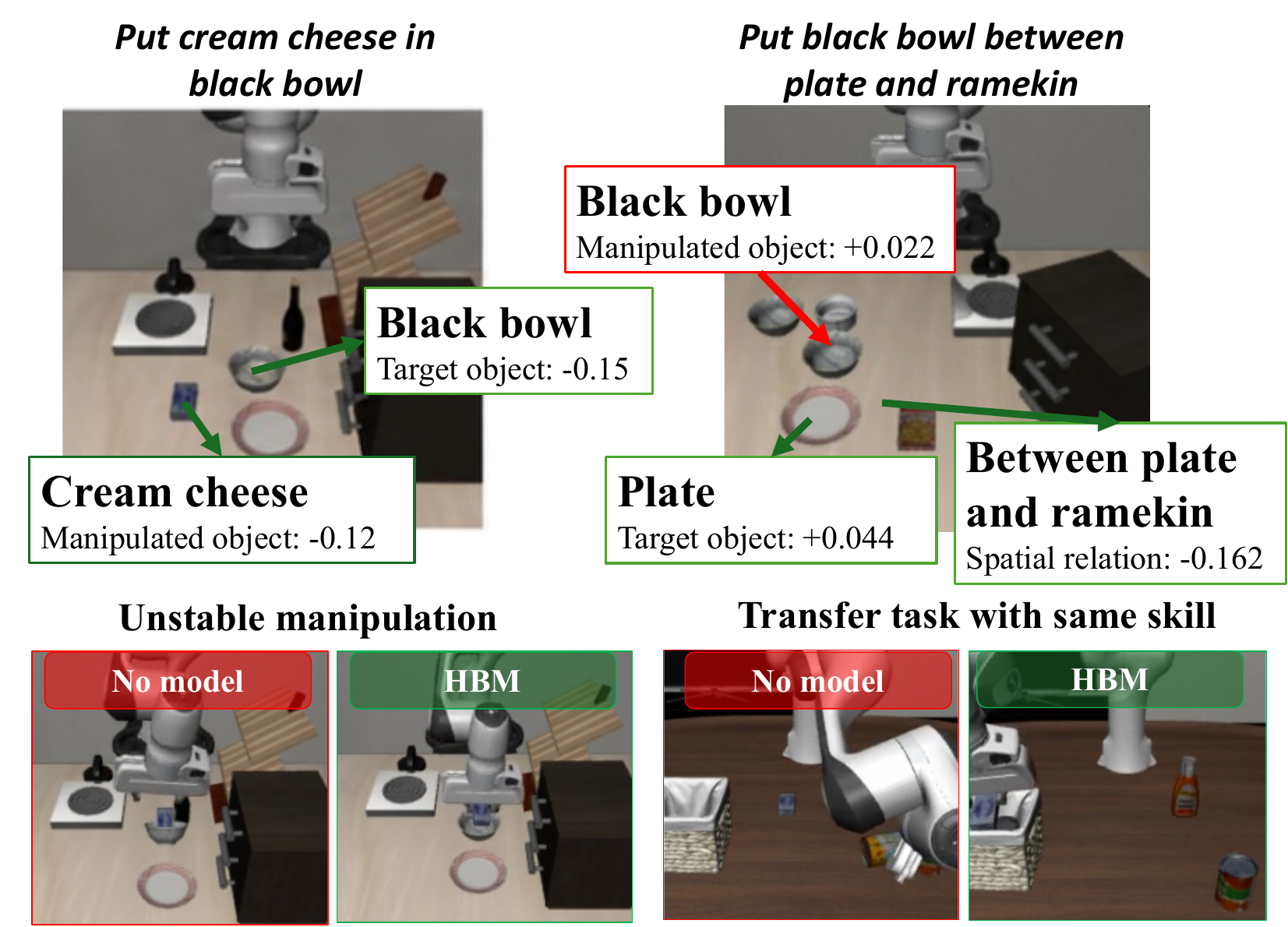}
    \caption{\textbf{Hierarchical Bayesian model (HBM) for hypergradient prediction on LIBERO} (\cref{sec:bayes-model}). \textbf{Top:} Attribute effects $\beta_a$ (manipulated object, target object, etc.) for two training clips; negative values indicate helpful influence and vice versa. The black bowl is helpful as a target ($\beta<0$), but as a manipulated object it is the most overrepresented training mode ($\approx36\%$) with non-negative $\beta$. Its sampling mass therefore decreases ($36.4\%\to31.1\%$), reallocating exposure toward cream cheese as the manipulated object ($3.1\%\to11.9\%$). 
    \textbf{Bottom panel:} Typical Failure Modes (FM) of model-free mixing baseline on target and transfer validation tasks, that HBM recovers.}
    \label{fig:bayesian-model}
\end{figure}

% \begin{wrapfigure}{r}{0.4\linewidth}

% \end{wrapfigure}

Solving \cref{eq:p-MD} requires leaf-effect estimates $\hat{\mu}_z$, but direct estimation from limited data in high resolution leaf spaces is unstable, as many semantically meaningful leaves may have few sampled clips. We therefore use a hierarchical Bayesian model (HBM) to estimate leaf effects from budget-limited hypergradient measurements \citep{gelman2006multilevel,gelman1995bayesian}.
% and an empirical mean based on one or two
% hypergradients can be dominated by noise. This is amplified by the
% exponentiated update in \cref{eq:leaf_mirror_descent_closed_form}: a
% spuriously favorable empirical effect can produce an unstable increase in
% sampling mass.
 We model the hypergradient using a Gaussian distribution as $h_i\mid \mu_{z_i} \sim \mathcal{N}(\mu_{z_i},\sigma^2)$ and propose a linear prediction model for $\hat{\mu}_z$ that captures the effect of all attributes relative to each other and on the particular leaf:
% \begin{equation}\label{eq:hierarchical_leaf_model}
%     \hat{\mu}_z
%     =
%     \alpha
%     +
%     \sum_{a=1}^{A}\beta_{a}c_a(z)
%     +
%     u_z, 
% \end{equation}
% Preamble

\begin{equation}\label{eq:hierarchical_leaf_model}
\hat{\mu}_z
=
\underbrace{\textcolor{globalcolor}{\alpha}}_{\text{Global}}
+
\underbrace{
    \textcolor{attrcolor}{\sum_{a=1}^{A}\beta_{a,k}}
}_{\text{Attribute level}}
+
\underbrace{\textcolor{leafcolor}{u_z}}_{\text{Leaf level}}.
\end{equation}
The global intercept $\alpha$ captures the average validation effect of
training data for calibration.  We use Gaussian priors for $\beta_{a,k} \sim \mathcal{N}(0,\tau_a^2)$ to capture the contribution of attribute value $a$ for $k \in \{1,\dots,M_a\}$;  and $u_z \sim \mathcal{N}(0,\tau_{l}^2)$ to capture the residual
leaf-specific variation. Here, $\tau_a$ and $\tau_l$ are learnt from the aggregate data for each attribute and a global leaf level variance respectively. 
Together, they determine how much the data support differentiation
across attribute values and individual leaves.  
$\tau_a$ and $\tau_l$ are later used in deciding anchor distribution for prior design (\cref{sec:tilt-prior,eq:validation_oriented_prior}). 

We use two-stage empirical Bayes inference to estimate the means of $\beta_a$ and $u_z$. First, we estimate variance components $\{\tau_a^2\}_{a=1}^A,\tau_l^2,\sigma^2$ via restricted maximum likelihood (REML) \citep{patterson1971recovery} and fit $\alpha$ to the data mean using ridge-regularized generalized least squares (GLS). Conditioned on these variances, we compute closed-form Gaussian posterior means $\hat{\mu}_z=\mathbb{E}[\mu_z\mid\{h_i\}_{i=1}^B]$ through Henderson's mixed-model equations \citep{henderson1975best}. \cref{app:training} details the inference procedure. \cref{fig:bayesian-model} illustrates learned attribute effects $\beta_{a,k}$ for two  clips in the LIBERO task discussed later. Here $u_z\approx0$, and attributes explain nearly all leaf-specific variation. Under this model, for sparsely sampled leaves, $\hat{\mu}_z$ borrows statistical strength from well-sampled leaves sharing scenario primitives rather than relying on empirical means from few observations (\cref{fig:budget-libero}).

While hierarchical modeling improves hypergradient estimates for undersampled leaves, budget-limited sampling under $p_0$ may still miss rare, validation-critical leaves entirely (\cref{app:rare-sample}). Discovering these leaves is crucial for performance. We next introduce a prior that promotes discovery of diverse validation-relevant leaves.

\section{Validation-anchored prior for discovery of validation-critical leaves }\label{sec:tilt-prior}
\begin{figure}
    % \vspace{-10pt}
    \centering
    \includegraphics[width=\linewidth]{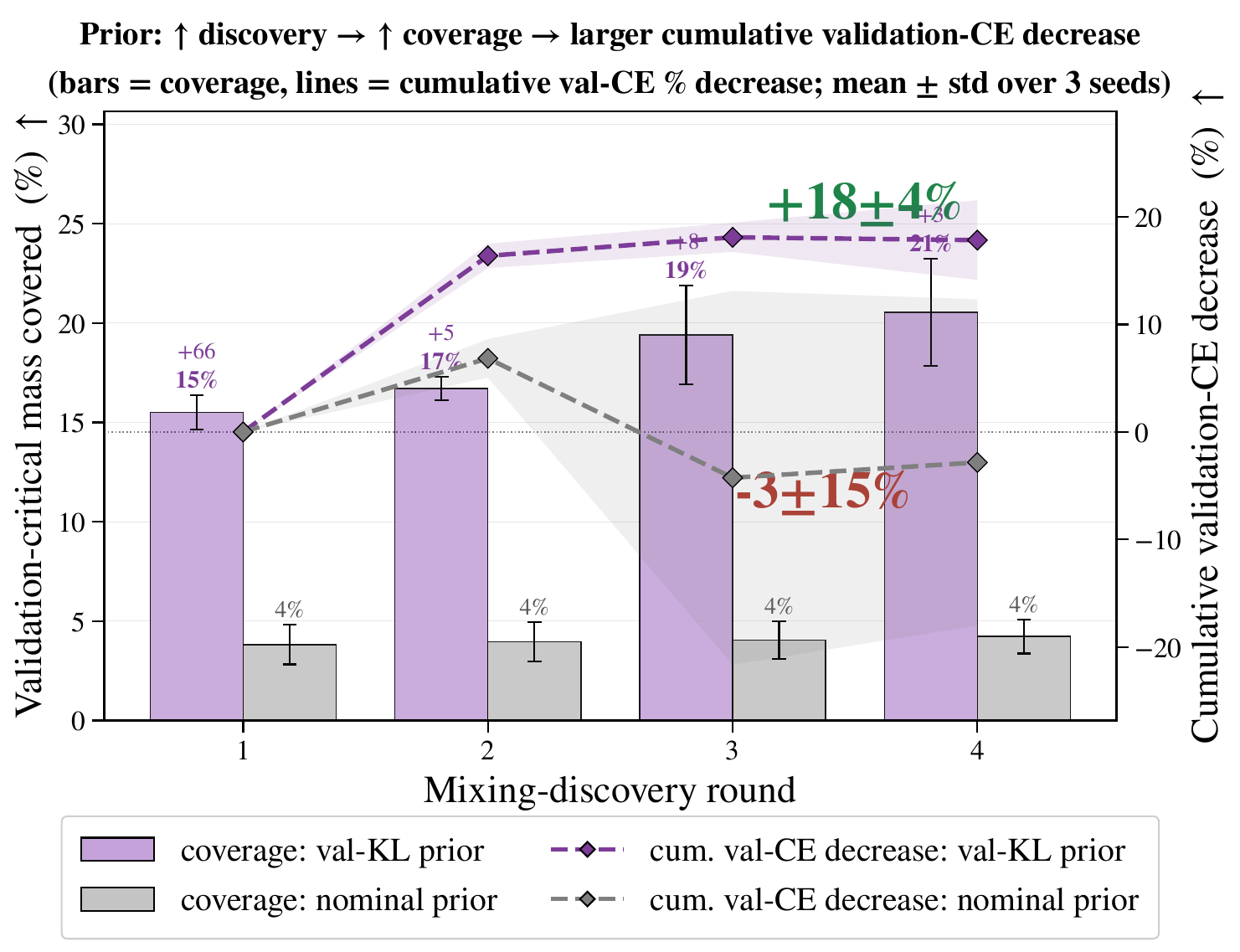}
    \caption{\textbf{Effect of validation anchored prior on coverage \& performance improvement. Physical AI-AV, 194k dataset, Cosmos-Reason 2B finetuning.} $p_r$ encourages discovery of validation critical leaves, leading to consistent reduction in validation loss, as opposed to a net increase in loss under $p_0$ (\cref{eq:validation_oriented_prior}).}
    \label{fig:valkl-effect}
    \vspace{-10pt}
\end{figure}

The KL term in \cref{eq:p-MD} anchors the update to $p_r$, typically set to $p_t$ \citep{chen2025aioli}, with $p_t=p_0$ at $t=0$. If $p_0$ assigns little mass to validation-critical clips, budget-limited acquisition may miss their hypergradients, providing no feedback to increase their sampling probability. LLM methods mitigate this challenging by reducing evaluation costs using smaller proxy models \citep{xie2023doremi}, but for physical-AI, suitable proxies may be unavailable or require additional fine-tuning to predict hypergradients accurately. We instead increase exposure to validation-relevant clips through a validation-oriented anchor $p^*$, such as $p_{\mathrm{val,l}}$. At $t=0$, we construct $p_r$ by combining $p^*$ with the nominal training distribution $p_0$:
\begin{equation}\label{eq:validation_oriented_prior}
p_r
=
\arg\min_{p\in\Delta^{|\mathcal Z|}}
\mathrm{KL}(p\Vert p_0)
+
\lambda
\mathrm{KL}(p^*\Vert p).
\end{equation}
Here, $\lambda$ controls the shift from $p_0$ toward $p^*$; subsequent rounds ($t>0$) use $p_t$ as the prior. To limit overfitting to $p^*$, we heuristically upper-bound $\lambda$ by comparing $\mathrm{TV}(p_r,p_0)$ and $\mathrm{TV}(p_r,p^*)$ (\cref{app:lambda-ablation}). Validation anchoring increases exposure to critical leaves, enabling faster, more consistent validation gains, particularly in large leaf spaces such as our multi-round AV experiment (\cref{fig:valkl-effect,fig:tsne-discovery}).

\textbf{Choosing the anchor distribution.}
When shared attribute effects strongly explain hypergradients, attribute-based anchoring may generalize better than $p^*=p_{\mathrm{val,l}}$. We therefore also consider $p^*=p_{\mathrm{val,a}}$, the validation attribute distribution projected onto leaf space for mixing (see \cref{app:attribute-space-projection} for derivation). To choose the anchor, we fit the HBM (\cref{eq:hierarchical_leaf_model}) on $K$ hypergradient measurements from examples sampled under $p_{\mathrm{val,l}}$, estimate $\tau_l,\tau_a$, and compute $R=\tau_l^2/\sum_a\tau_a^2$. We use attribute-space anchoring when $R\ll1$ indicating strong influence of attributes on the hypergradient (for e.g., $\mu_z \approx 0$ in LIBERO task, \cref{fig:bayesian-model}), and leaf-space anchoring otherwise. We summarize repeated estimates of $R$ using their geometric mean for greater stability under a small measurement budget $K$. \cref{alg:valid} summarizes our complete data mixing pipeline. 

\begin{algorithm}[t]
\caption{VALID}
\label{alg:valid}
\begin{algorithmic}[1]
\Require Model $\theta_0$, training and validation data $D_{\mathrm{tr}}, D_{\mathrm{val}}$,
budget $B$, mixing rounds $N$, steps per round $T$, $\gamma,\eta$
\State Construct scenario attributes and leaves $\mathcal{Z}$ offline
\State Initialize $p_r$ using the validation-oriented prior
(\cref{eq:validation_oriented_prior})
\For{$t=0,\ldots,N-1$}
    \State Collect $B$ hypergradients $\{h_i\}_{i=1}^B$
    at $\theta_t$ by sampling under $p_r$
    \State Fit HBM and predict leaf effects $\hat{\mu}_z$
    (\cref{eq:hierarchical_leaf_model})
    \State Update:
    $p_{t+1,z}\propto p_{r,z}\exp(-\eta\hat{\mu}_z)$ (\cref{eq:p-MD})
    \State Train $\theta_t$ for $T$ steps under $p_{t+1}$
    to obtain $\theta_{t+1}$
    \State $p_r\gets p_{t+1}$
\EndFor
\State \Return $\theta_N$
\end{algorithmic}
\end{algorithm}

% The KL term in \cref{eq:p-MD} makes the update relative to $p_r$, generally set to $p_t$,  \citep{chen2025aioli}. At $t=0$, $p_0=\pi_{\mathrm{tr}}$. If $p_0$ samples critical validation centric data sparsely, such clips are never observed, and their feedback signal is never made available, leading to a circular problem, which can be only resolved by ensuring validation related clips have sufficient representation in training dataset. To resolve this issue, at $t=0$ we regularize the prior $p_r$ using information from validation distribution $\nu_{\mathrm{val}}$, as well as $p_0$, so that $p_r$ is given by:

% In our experiments, this addition has the biggest impact on the mixing.

% When evidence-bank constraints are active, we use their local leaf effects
% $\widetilde{\nu}_{r,z}$ and solve the convex constrained counterpart:
% \begin{equation}
% \begin{aligned}
%     \min_{p\in\Delta^{|\mathcal{Z}|}}
%     \qquad &
%     \sum_z p_z\widetilde{\mu}_z
%     +
%     \frac{1}{\eta}\mathrm{KL}(p\Vert p_t)
%     \\
%     \text{subject to}
%     \qquad &
%     M_r(\theta_t;D_{\mathrm{ev}})
%     +
%     \sum_z (p_z-p_{t,z})\widetilde{\nu}_{r,z}
%     \leq \tau_r,
%     \qquad r\in\mathcal{R}.
%     \label{eq:constrained_leaf_mirror_descent}
% \end{aligned}
% \end{equation}
% Equation~\eqref{eq:leaf_mirror_descent_closed_form} is recovered whenever no
% constraint is active.

%% file: sec/4_experimental_setup.tex
\section{Experimental Validation}\label{sec:exp}
% \begin{figure}
%     \centering
%     \includegraphics[width=0.5\linewidth]{}
%     \caption{Caption}
%     \label{fig:placeholder}
% \end{figure}
% Preamble: \usepackage{booktabs}

We perform experimental evaluation on two applications, (1) \textbf{robotic manipulation}: VLA finetuning using \textsf{$\pi_{0.5}$} \citep{intelligence2025pi} on LIBERO dataset \citep{liu2023libero} and \textsf{Robobrain} VLM finetuning on Sharerobot dataset for an affordance task \citep{ji2025robobrain}, and (2) \textbf{autonomous vehicle (AV)}: \textsf{Cosmos-Reason2B} VLM finetuning \citep{nvidia2025cosmosreason2} using PhysicalAI-Autonomous-Vehicles \citep{nvidia_physicalai_av} (hereafter PhysicalAI-AV); used as pretraining stage of \textsf{Alpamayo-2B} VLA training \citep{wang2025alpamayo}.  \cref{tab:mixing-setups} discusses parameter selection (no. of leaves, hypergradient budget, etc.). See  \cref{app:experimental-setup} for implementation details. Below we discuss metrics and evaluation setups used in each task.

\subsection{VLA finetuning for robotic manipulation.} Manipulation tasks permit hypergradient estimation of the complete dataset at a modest computational cost, allowing us to isolate the value of leaf-based mixing and prior anchoring.
For RoboBrain task, we train a LoRA adapter on Robobrain VLM with an affordance dataset, using action-expert flow-matching loss as $L_{\mathrm{val}}$ for a tail-heavy validation set (sampling probability of $0.27$ under the training distribution) for two rounds of mixing for 300 training steps each. We report $L_{\mathrm{val}}$, IoU, and the fraction of predictions with IoU $\geq0.25$ (Acc@0.25) on an evaluation set twice the size of $D_{\mathrm{val}}$, sampled from $p_{\mathrm{val,l}}$ (\cref{app:robobrain}).

For LIBERO task, we fine-tune $\pi_{0.5}$'s action expert using its loss for single stage mixing with 3k training steps for a validation set of 13 episodes spanning three tasks with \textit{cream cheese} as the manipulated object. We evaluate skill generalization on additional transfer tasks and report closed-loop success over 20 trials per task for both sets (\cref{tab:libero-pred}). Validation and transfer task details in \cref{app:robobrain,app:libero}.

% These tasks estimate hypergradients for the entire dataset due to low cost of computation, and we use them to analyze the value of leaf space for data mixing and prior anchoring. 
% With \textsf{Robobrain} we finetune a LoRA adapter on an affordance dataset, with $L_{\text{val}}$ as the flow matching loss of the action expert on validation dataset chosen to be a collection of tail heavy tasks. We report $L_{\text{val}}$, IoU and fraction of predictions with IoU $\ge$ 0.25 (Acc@0.25) as eval metrics on a dataset 2$\times$ size of $D_{\mathrm{val}}$ sampled from $p_{\mathrm{val,l}}$ (\cref{tab:robobrain}). 

% For $\pi_{0.5}$ finetuning, we finetune the action expert for action expert loss on a target set with 13 episodes involving 3 tasks with `cream cheese' as the manipulated object. We also construct a set of transfer tasks to test skill generalization (\cref{tab:libero-pred}), and report closed loop success 20 trials/task as an evaluation metric. Details of validation and transfer tasks are provided in \cref{app:robobrain,app:libero}. 

\subsection{VLM finetuning for autonomous driving.} 
 The AV setup uses a tighter hypergradient budget than manipulation due to more expensive network probing, larger datasets, and a sparsely populated leaf space. We use it to evaluate influence prediction and long-horizon mixing.

We use \textsf{PhysicalAI-AV}, an open-source dataset of real 20-second driving clips containing video and egomotion (the ego vehicle's trajectory), with reasoning annotations for 39k clips. We fine-tune a \textsf{Cosmos-Reason 2B} checkpoint using next-token CE loss, for a handcrafted validation set of approximately 2,400 clips representing a variety of urban driving conditions. We conduct a single stage experiment using 39k training clips on trajectory and reasoning finetuning with $\approx1.6\text{k}$ leaves, 2k fine-tuning steps, and a hypergradient budget of $B=1000$ clips. We also evaluate five mixing rounds on 194k clips spanning 14k leaves, using trajectory CE as the validation objective. For the 39k setup, we report trajectory and reasoning CE, and average ADE on an evaluation set $1.5\times$ the size of $D_{\mathrm{val}}$, sampled from $p_{\mathrm{val,l}}$ (\cref{tab:driving}). Implementation details in \cref{app:exp-av}.

\paragraph{Baselines \& Ablations.}
\cref{tab:driving,tab:libero-pred,tab:robobrain} compare baselines and ablations on manipulation and AV (39k) tasks. Motivated by domain based mixing \citep{xie2023doremi}, \textsf{Source} uses $p_r=p_0$ and mixes over scenario leaves in manipulation (82 in RoboBrain; 41 in LIBERO), where leaf counts are small, and fixed, coarse road-topology partitions in AV, which encode validation-relevant structure. \textsf{Static} refers to no mixing and \textsf{DynaMiCS} combines source-based mixing with probing in place of gradient-based influence \citep{gualdoni2026dynamics}. Manipulation experiments additionally include \textsf{Clip mixing}, which uses individual clips as the scenario space \citep{agia2025cupid,dass2026datamil}. All baselines use matched probing/influence estimation budget and identical experimental settings with 3 seeds.

To isolate component contributions of our approach, \textsf{Val-match} uses a fixed training distribution with $p_{\mathrm{val,l}}$. $\lambda=0$ uses $p_0$ as the prior, ablating \cref{eq:validation_oriented_prior} and \textsf{Val-leaf/Val-attr} evaluate the anchoring heuristic $R$ by swapping the prior's anchor space. \textsf{Val-fixed (attr., leaf)} tests adaptive mixing against fixed sampling from $p_{\mathrm{val,a}}$ and $p_{\mathrm{val,l}}$, respectively. 

\cref{tab:budget_ablation} varies the LIBERO budget $B$, comparing raw empirical estimates (no model), continuous DINOv2 embedding \citep{oquab2023dinov2} with MLP based hypergradient prediction, and HBM to assess predictors and scenario spaces under limited budgets. Additional analyses cover DINOv2 scenario representations for AV (\cref{app:extension-embed}), LLM-based influence prediction for LIBERO (\cref{app:extension-llm}), scaling-law mixing over coarse clusters \citep{dimlioglu2026scaling} (\cref{app:extension-scaling-law}), VLM ablation for attribute and leaf labeling on AV (\cref{app:extension-vlm-ablation}), robustness to scenario perturbations on LIBERO (\cref{app:extension-robustness}), and fine-grained evaluation across all tasks (\cref{app:extension-finegrained}).

\paragraph{Hyperparameter selection.}
We use $ 0.1\leq\lambda\leq0.25$ and $\eta=0.25$ across settings and baselines, with ablations in \cref{app:lambda-ablation}. Larger values of either induce overly aggressive reweighting and degrade validation performance. The optimizer learning rate $\alpha_s$ follows a predefined cosine-decay schedule over a fixed training horizon. Warm-start duration and mixing duration $T$ follow default settings, adjusted based on performance saturation (\cref{tab:mixing-setups}).

\section{Results \& Discussion}
\begin{figure*}
    \centering
    \includegraphics[width=\linewidth]{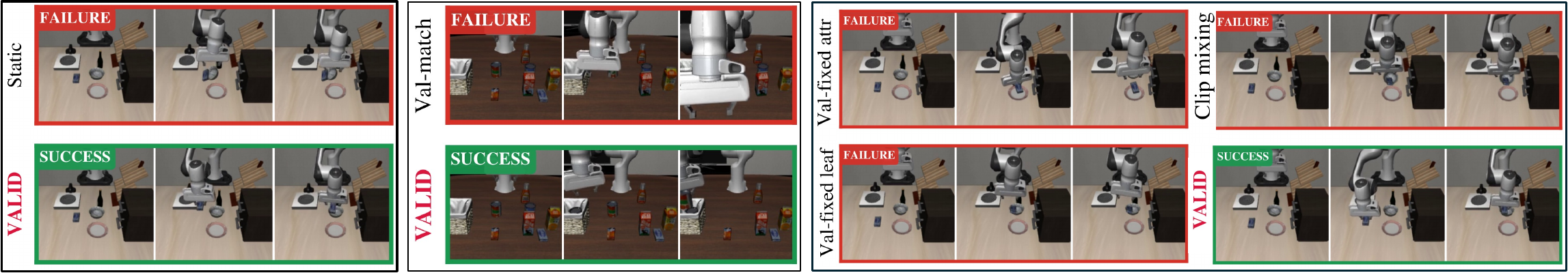}
    \caption{\textbf{Repairing typical failures with VALID in LIBERO task.} Left-to-right: \textsf{VALID} repairs persistent failure modes pertaining to (1) task instability, seen in nominal training (\textsf{Static}) baseline, (2) poor generalization/overfitting, seen in \textsf{Val-match, Val-HG}, (3) robustness to perturbations, seen in \textsf{Clip mixing} and \textsf{Val-fixed} ablations. }
    \label{fig:fm_libero}
\end{figure*}

\begin{table}
\centering
\caption{\textbf{Baseline comparison, LIBERO task .} Closed-loop success mean $\pm$ std over three seeds. bold: best baseline, underline: second best.}
\label{tab:libero-pred}
\begingroup
\footnotesize
\setlength{\tabcolsep}{2.5pt}
\renewcommand{\arraystretch}{1.15}
\begin{tabular*}{\columnwidth}{@{\extracolsep{\fill}}lcc@{}}
\toprule
Method & On-target $\uparrow$ & Transfer $\uparrow$ \\
\midrule
\textbf{VALID} & $0.956\,\pm\,0.021$ & $\mathbf{0.722\,\pm\,0.042}$ \\

DynaMiCS & $0.911\,\pm\,0.070$ & $0.611\,\pm\,0.008$ \\
Static & $0.889\,\pm\,0.008$ & $0.639\,\pm\,0.109$ \\
Clip mixing & $0.961\,\pm\,0.034$ & $0.650\,\pm\,0.036$ \\
Source ($\lambda=0$) & $0.883\,\pm\,0.036$ & $\underline{0.717\,\pm\,0.027}$ \\
\midrule
\multicolumn{3}{c}{\textbf{Ablations}} \\
\midrule
Val-leaf & $\underline{0.972\,\pm\,0.008}$ & $0.656\,\pm\,0.008$ \\
Val-fixed (attr.) & $0.894\,\pm\,0.061$ & $0.672\,\pm\,0.070$ \\
Val-fixed (leaf) & $0.911\,\pm\,0.016$ & $0.572\,\pm\,0.067$ \\
Val-match & $\mathbf{0.978\,\pm\,0.021}$ & $0.000\,\pm\,0.000$ \\
% Val-HG & $0.994\,\pm\,0.008$ & $0.239\,\pm\,0.104$ \\
\bottomrule
\end{tabular*}
\endgroup
\end{table}

\begin{table}[t]
\centering
\caption{\textbf{Baseline comparison, Robobrain task.} Mean $\pm$ std over three seeds. bold: best baseline, underline: second best.}
\label{tab:robobrain}
\begingroup
\scriptsize
\setlength{\tabcolsep}{2.5pt}
\renewcommand{\arraystretch}{1.15}
\resizebox{\columnwidth}{!}{%
\begin{tabular}{@{}lccc@{}}
\toprule
% \multicolumn{4}{c}{\texttt{tail\_heavy\_2x} (2$\times$ eval)} \\
% \cmidrule(lr){1-4}
Method & Val loss $\downarrow$ & mIoU $\uparrow$ & Acc@.25 $\uparrow$ \\
\midrule
\textbf{VALID}
& \underline{$0.702\,\pm\,0.002$}
& $\mathbf{0.168\,\pm\,0.016}$
& $\mathbf{0.348\,\pm\,0.038}$ \\
DynaMiCS
& $0.718\,\pm\,0.002$
& $0.137\,\pm\,0.012$
& $0.291\,\pm\,0.024$ \\
Clip mixing
& $\mathbf{0.690\,\pm\,0.003}$
& $0.139\,\pm\,0.018$
& $0.333\,\pm\,0.016$ \\
Static
& $0.723\,\pm\,0.002$
& $0.115\,\pm\,0.012$
& $0.213\,\pm\,0.095$ \\
Source ($\lambda=0$)
& $0.822\,\pm\,0.002$
& $0.019\,\pm\,0.006$
& $0.032\,\pm\,0.031$ \\
\midrule
\multicolumn{4}{c}{\textbf{Ablations}} \\
\midrule
Val-leaf
& $0.725\,\pm\,0.002$
& $0.136\,\pm\,0.005$
& $0.330\,\pm\,0.011$ \\
Val-fixed (attr.)
& $0.715\,\pm\,0.003$
& \underline{$0.146\,\pm\,0.009$}
& $0.307\,\pm\,0.020$ \\
Val-fixed (leaf)
& $0.734\,\pm\,0.003$
& $0.132\,\pm\,0.004$
& \underline{$0.339\,\pm\,0.002$} \\
Val-match
& $1.012\,\pm\,0.019$
& $0.114\,\pm\,0.007$
& $0.272\,\pm\,0.004$ \\
% Val-HG
% & $1.006\,\pm\,0.009$
% & $0.106\,\pm\,0.006$
% & $0.247\,\pm\,0.021$ \\
\bottomrule
\end{tabular}%
}
\endgroup
\end{table}

% \begin{table}[t]
% \centering
% \caption{\textbf{Baseline comparison, Robobrain task.} Mean $\pm$ std over three seeds. bold: best baseline, underline: second best.}
% \label{tab:robobrain}
% \begingroup
% \scriptsize
% \setlength{\tabcolsep}{2.5pt}
% \renewcommand{\arraystretch}{1.15}
% \resizebox{\columnwidth}{!}{%
% \begin{tabular}{@{}lccc@{}}
% \toprule
% % \multicolumn{4}{c}{\texttt{tail\_heavy} (HG target)} \\
% % \cmidrule(lr){1-4}
% Method & Val loss $\downarrow$ & mIoU $\uparrow$ & Acc@.25 $\uparrow$ \\
% \midrule
% \textbf{Ours}
% & \underline{$0.702\,\pm\,0.001$}
% & $\mathbf{0.167\,\pm\,0.016}$
% & $\mathbf{0.351\,\pm\,0.043}$ \\
% DynaMiCS & 0.718 $\pm$ 0.002& 0.137 $\pm$ 0.014& 0.291 $\pm$ 0.030\\
% Clip mixing
% & $\mathbf{0.689\,\pm\,0.004}$
% & $0.139\,\pm\,0.022$
% & $0.338\,\pm\,0.019$ \\
% Static
% & $0.722\,\pm\,0.002$
% & $0.115\,\pm\,0.012$
% & $0.219\,\pm\,0.092$ \\
% Source ($\lambda=0$)
% & $0.823\,\pm\,0.002$
% & $0.016\,\pm\,0.005$
% & $0.026\,\pm\,0.027$ \\
% \midrule
% \multicolumn{4}{c}{\textbf{Ablations}} \\
% \midrule

% Val-leaf
% & $0.724\,\pm\,0.003$
% & $0.136\,\pm\,0.005$
% & $0.332\,\pm\,0.014$ \\

% Val-fixed (attr.)
% & $0.715\,\pm\,0.003$
% & \underline{$0.146\,\pm\,0.009$}
% & $0.303\,\pm\,0.021$ \\
% Val-fixed (leaf)
% & $0.733\,\pm\,0.003$
% & $0.132\,\pm\,0.004$
% & \underline{$0.341\,\pm\,0.006$} \\
% Val-match
% & $1.008\,\pm\,0.017$
% & $0.114\,\pm\,0.008$
% & $0.275\,\pm\,0.003$ \\
% % Val-HG
% % & $1.004\,\pm\,0.010$
% % & $0.106\,\pm\,0.006$
% % & $0.254\,\pm\,0.019$ \\

% \bottomrule
% \end{tabular}%
% }
% \endgroup
% \end{table}

\begin{table}
\centering
\caption{\textbf{Baseline comparison, AV task.} Mean $\pm$ std over three seeds. bold: best baseline, underline: second best.}
\label{tab:driving}
\scriptsize
\setlength{\tabcolsep}{2.5pt}
\renewcommand{\arraystretch}{1.15}
\resizebox{\columnwidth}{!}{%
\begin{tabular}{@{}lccc@{}}
\toprule
Method & Reason.\ CE $\downarrow$ & Traj.\ CE $\downarrow$ &  Avg. ADE [m] $\downarrow$ \\
\midrule
\textbf{VALID}
& $\mathbf{0.521\,\pm\,0.001}$
& $\underline{1.272\,\pm\,0.004}$
& $\underline{1.977\,\pm\,0.982}$ \\
DynaMiCS
& $0.771\,\pm\,0.009$
& $1.318\,\pm\,0.014$
& $2.793\,\pm\,0.303$ \\
Static
& $0.568\,\pm\,0.001$
& $1.276\,\pm\,0.004$
& $2.043\,\pm\,1.026$ \\
Source
& $0.535\,\pm\,0.006$
& $1.272\,\pm\,0.003$
& $\mathbf{1.929\,\pm\,0.949}$ \\
\midrule
\multicolumn{4}{c}{\textbf{Ablations}} \\
\midrule
Val-attr
& $0.540\,\pm\,0.023$
& $1.275\,\pm\,0.006$
& $2.471\,\pm\,0.734$ \\
$\lambda=0$
& $0.527\,\pm\,0.007$
& $\mathbf{1.271\,\pm\,0.004}$
& $2.010\,\pm\,1.106$ \\

Val-fixed (attr.)
& $0.525\,\pm\,0.001$
& $1.281\,\pm\,0.000$
& $2.899\,\pm\,0.551$ \\
Val-fixed (leaf)
& $0.522\,\pm\,0.000$
& $1.277\,\pm\,0.001$
& $3.320\,\pm\,0.427$ \\
Val-match
& $0.710\,\pm\,0.002$
& $1.420\,\pm\,0.002$
& $2.554\,\pm\,0.920$ \\

\bottomrule
\end{tabular}%
}
\end{table}

Our approach generalizes across several training data scales (39k and 194k clips, AV setup), validation datasets and fine-tuning objectives (\cref{tab:robobrain,tab:libero-pred,tab:driving}). These settings let us investigate the following common questions:  When does a nominal training mixture fail to expose the scenarios that matter for a downstream evidence bank? Can validation-aware mixing correct this mismatch without collapsing onto the validation distribution? Our analysis is organized around three hypotheses.
\begin{itemize}
    \item \textbf{H1}: A validation-anchored prior improves access to validation-relevant leaves underrepresented in the nominal training distribution without overfitting to validation tasks.
    \item \textbf{H2}: Leaf space representation and hierarchical modeling enable reliable influence estimation under sparse observations or limited hypergradient budgets.
    \item \textbf{H3}: The resulting mixture remains stable across repeated mixing rounds, allowing improvements to accumulate beyond a single reweighting step.
\end{itemize}
We analyze each hypothesis in the following subsections.
% Our analysis is organized around three hypotheses.
% \begin{itemize}
%     \item 
% \end{itemize}
% \textbf{(H1)} First, a validation-anchored prior should improve access to validation-relevant leaves when the nominal training distribution under-represents them. \textbf{(H2)} Second, hierarchical modeling should make leaf-level influence estimates usable when the leaf space is sparse for direct empirical estimation, or the hypergradient budget is limited. \textbf{(H3)} Third, the resulting mixture should remain stable across repeated mixing rounds, so that improvements accumulate rather than arise from a one-round reweighting artifact. We analyze each hypothesis below.

\subsection{Validation anchored prior improves task relevant scenario diversity}

Our validation-anchored prior $p_r$ improves task-relevant coverage, with the heuristic favoring attribute-space anchoring for manipulation ($R\ll1$) and leaf-space anchoring with $p_{\mathrm{val,l}}$ for AV ($R>1$). The heuristic works effectively, as these choices outperform \textsf{Val-leaf} in manipulation and \textsf{Val-attr} in AV (\cref{tab:libero-pred,tab:robobrain,tab:driving}). 
\cref{fig:lambda-ablation} shows robustness across the supported $\lambda$ range: large values ($\lambda\ge10$) favor target performance at the expense of transfer, consistent with \textsf{Val-match}, whereas small values ($\lambda\le0.1$) weaken anchoring and reduce target performance.

\paragraph{$p_r$ balances target performance and generalization.}
In LIBERO, \textsf{Val-match} achieves the highest on-target performance but 0\% transfer success. Our KL-based anchoring (\cref{eq:validation_oriented_prior}) performs well on target while achieving the highest transfer success. In Robobrain, removing anchoring ($\lambda=0$) reduces RoboBrain IoU from $0.168$ to $0.019$ demonstrating the value of targeted exposure for rare or tail-heavy objectives. This performance improvement on validation is achieved with no loss in general performance relative to \textsf{Static} (\cref{app:extension-finegrained},\cref{tab:robobrain-uniform}).  Overall, anchoring improves at least one metric in every setting.

% Validation-relevant leaves may be rare under the nominal training mixture, limiting both their training exposure and influence feedback. The validation-anchored prior $p_r$ tackles this issue  by promoting task-relevant scenario diversity. or manipulation, $R\ll1$ favors attribute coverage, so we anchor in attribute space (\cref{tab:libero-pred,tab:robobrain}); for AV, $R>1$ favors leaf coverage, so we use $p_{\mathrm{val,l}}$. LIBERO results (\cref{tab:libero-pred}) for \textsf{Val-match} shows that directly using validation distribution for training achieves highest performance on validation task, but suffers from overfitting (0\% success rate at transfer tasks). Our KL-based mixing based approach (\cref{eq:validation_oriented_prior}) improves target performance in a meaningful way by learning skills useful for non-target task, leading to the highest transfer task success rate. 

% Comparisons with $\lambda=0$, especially for Robobrain (\cref{tab:robobrain}, IoU $0.019$ versus $0.168$ for \textsf{VALID}) isolate the benefit of prior anchoring for tail heavy or rare deployment targets. (\cref{app:extension-finegrained}) also shows that this improvement in validation task is achieved without compromising on general performance compared to \textsf{Static}. Overall, prior modification improves at least one evaluation metric in each setting. In LIBERO, removing anchoring ($\lambda=0$ baseline) degrades on-target performance even below \textsf{Static}, highlighting the importance of targeted scenario exposure. 

\begin{figure}
    \centering
    \includegraphics[width=\linewidth]{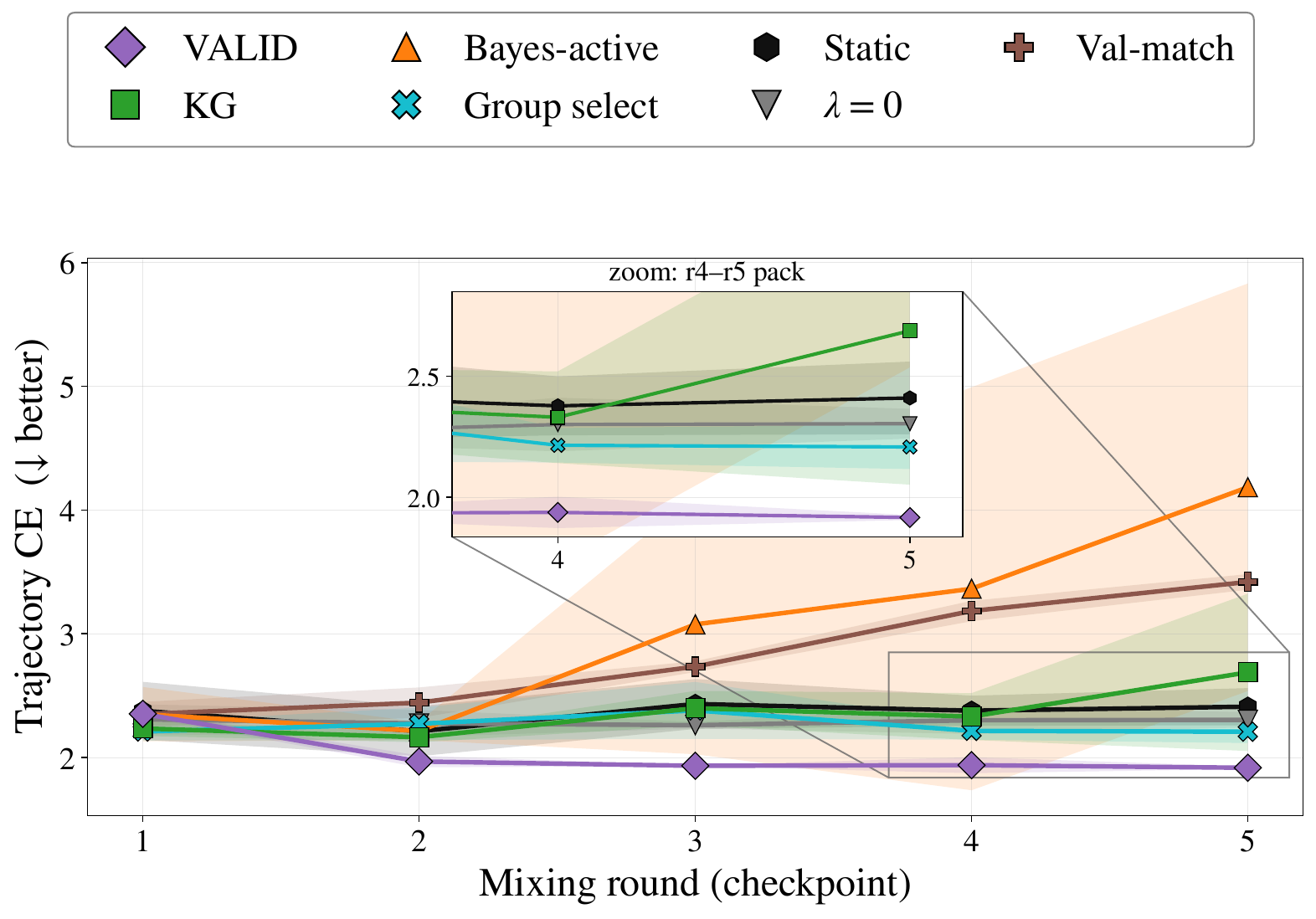}
    \caption{\textbf{Baseline comparison on Physical AI-AV, 194k dataset, Cosmos-Reason 2B finetuning.} Validation losses in the 194k dataset for \textsf{PAI-AV} finetuning on \textsf{Cosmos-Reason2B} VLM, on multi-round mixing setup. \textsf{VALID} accumulates advantage across each round, unlike \textsf{Bayes-Active} and \textsf{KG}, that overfit early and eventually deteriorate.}
    \label{fig:baselines}
\end{figure}

\paragraph{Prior-based scenario discovery outperforms acquisition-only alternatives under limited budgets.}
We compare scenario discovery under $p_r$ with \textsf{Bayes-active} and \textsf{KG}, which select AV hypergradient evaluations using uncertainty-driven criteria. Results (\cref{fig:baselines}) suggest that promoting diversity in the training distribution yields greater gains than targeting diversity in influence measurements. Consistently,  prior induced discovery leads to greater validation-loss reductions (\cref{fig:valkl-effect,fig:tsne-discovery}).

\subsection{HBM effectively predicts leaf effects and attribute interactions}

% \begin{figure}
%     \centering
%     \includegraphics[width=\linewidth]{figures/fm_typical_libero.pdf}
%     \caption{\textbf{Repairing typical failures with VALID.} Typical Failure Modes (FM) of nominal training (no-mixing) baseline in LIBERO task, that are repaired by VALID through efficient sampling (FM 1), learning where to downsample to prevent memorization of trajectory (FM 2 \& 3), consequently learning the underlying skill on transfer tasks (FM 4). }
%     \label{fig:fm_libero}
% \end{figure}
% \paragraph{Semantic leaves and hierarchical prediction under limited budgets.}
We evaluate whether semantic leaf representations combined with HBM prediction make validation-directed influence usable when exhaustive estimation is computationally infeasible. Our approach consistently outperforms DINOv2 embeddings with an MLP across LIBERO hypergradient budgets (\cref{tab:budget_ablation}). We conjecture that influence-irrelevant information in embeddings hinders prediction under limited supervision, especially for high-dimensional multi-camera AV clips (\cref{app:extension-embed}). Compact attributes and leaves instead support prediction across budgets and datasets.

% We evaluate whether semantic leaf representations combined with HBM prediction make validation-directed influence usable when exhaustive estimation is computationally infeasible. On LIBERO, this combination consistently outperforms continuous DINOv2 embeddings with an MLP predictor across hypergradient budgets (\cref{tab:budget_ablation}). We conjecture that embeddings retain scenario information unrelated to training influence, increasing prediction difficulty under limited supervision. This mismatch is especially pronounced in AV, where high-dimensional multi-camera clip embeddings and a small measurement budget make MLP prediction ineffective (\cref{app:extension-embed}). In contrast, attributes and leaves provide a compact semantic representation that supports prediction across budgets and datasets.

\paragraph{Learning predictive structure and robustness to annotation granularity.}
HBM improves leaf-space estimation through axis-level effects $\beta$ (\cref{eq:hierarchical_leaf_model}), which share information across leaves with common attributes to enable prediction for unmeasured leaves. This sharing is particularly effective in LIBERO, where HBM maintains superior performance at low hypergradient budgets compared to raw empirical estimation (\textsf{No-model}, \cref{tab:budget_ablation}). At $B=200$, HBM's shared-attribute predictions enable learning a LIBERO task without direct hypergradient measurements (\cref{fig:budget-libero}).

Unlike the embedding-based MLP, HBM explicitly regularizes attributes through learned variances $\tau_a^2$: small values shrink unsupported effects toward zero. This also provides robustness to VLM-dependent annotation granularity (\cref{app:extension-vlm-ablation}). In AV, where alternative scene descriptions are especially plausible, \textsf{Gemini-4-argon} and \textsf{Claude-Opus-4.8} propose the same 15 attributes, whereas \textsf{GPT-6-Astra} proposes 37, of which only nine retain predictive relevance.

Meanwhile, residuals $u_z$ capture effects unexplained by attributes, with larger $\tau_l$ relative to $\tau_a$ indicating stronger leaf-specific variation when recoverable attribute effects are weak, observed in the AV task. This decomposition also  informs the anchoring choice through $R$ (\cref{eq:validation_oriented_prior}).

\paragraph{Interpretable allocation and skill generalization.}
In LIBERO, $\tau_a$ versus $\tau_l$ reveals three dominant attributes (\cref{fig:tau-libero}) whose effects explain behaviors observed in \cref{fig:fm_libero}. The model downweights prevalent black-bowl manipulation (\cref{fig:bayesian-model}) and upweights pick-and-place tasks and cream cheese, improving maneuver stability over \textsf{Static} and perturbation robustness over \textsf{Val-fixed} and \textsf{Clip mixing}.

\paragraph{Fine-grained leaves versus coarse mixing units.}
Our approach outperforms coarse \textsf{Source} mixing (\cref{tab:driving,tab:robobrain}) and probing-based \textsf{DynaMiCS} (\cref{tab:driving,tab:robobrain,tab:libero-pred}), especially in AV, where coarse sources obscure heterogeneous scenario effects (\cref{fig:introfig}). \textsf{DynaMiCS}'s group-level linear model \citep{gualdoni2026dynamics} cannot resolve opposing clip-level effects, such as improving Reasoning CE while worsening Trajectory CE. Results favor gradient-based estimation for fine-grained mixing, while probing remains practical for 5--6 groups. Coarse gradient aggregation also degrades LIBERO performance (\textsf{HG group}, \cref{app:libero}), highlighting the importance of both representation and estimator. HBM's gains over \textsf{Clip mixing}, (\cref{tab:libero-pred,tab:robobrain}) shows that fine-grained measurement alone by itself is insufficient, and supports combining semantically meaningful leaves with hierarchical influence prediction.

\begin{table}[t]
\centering
\small
\caption{\textbf{Hypergradient budget ablation on LIBERO.} Closed-loop success rate (mean$\pm$std over 3 training seeds). HBM = hierarchical-model; No-model = model-free selection over leaf space; DINO = DINOv2 embedding with MLP surrogate; Bold: best baseline. HBM and no-model coincide at full budget $B$.}
\label{tab:budget_ablation}
\begin{tabular}{llcc}
\toprule
Method & $B$ & On-target & Transfer  \\
\midrule
HBM & 100 & \textbf{0.911$\pm$0.039} & 0.644$\pm$0.028 \\
DINO & 100 & 0.900$\pm$0.036 & \textbf{0.694$\pm$0.016} \\
No-model & 100 & 0.906$\pm$0.021 & 0.644$\pm$0.057 \\
\midrule
HBM & 200 & \textbf{0.944$\pm$0.034} & 0.678$\pm$0.052 \\
DINO & 200 & 0.928$\pm$0.021 & \textbf{0.683$\pm$0.062} \\
No-model & 200 & 0.917$\pm$0.014 & 0.594$\pm$0.039 \\
\midrule
HBM & 1000 & \textbf{0.967$\pm$0.014} & \textbf{0.678$\pm$0.034} \\
DINO & 1000 & 0.944$\pm$0.008 & 0.622$\pm$0.031 \\
No-model & 1000 & $0.933\,\pm\,0.024$ & $0.617\,\pm\,0.059$ \\
\midrule
HBM & 1525 & \textbf{0.956$\pm$0.021} & \textbf{0.722$\pm$0.042} \\
DINO & 1525 & 0.917$\pm$0.036 & 0.722$\pm$0.008 \\
\bottomrule
\end{tabular}
\end{table}

\subsection{Validation-aware mixing remains beneficial over long-horizon training}

The cumulative effect of \textsf{VALID} persists over multi stage mixing in a long training horizon. 
% We conduct multi-round AV experiment with larger dataset (\cref{fig:baselines}) to test whether improvements compounds. We also perform two rounds of mixing for \textsf{Robobrain} task. \cref{fig:baselines} and \cref{tab:robobrain} show that our method achieves the lowest validation loss over 5 mixing rounds and 10,000 training steps. 
Overall, HBM over leaf space proves to be effective at handling large and sparse scenario spaces,  as observed in the 194k AV setting, with 14.7k observed leaves and only 1,000 hypergradient measurements (\cref{fig:baselines}). Direct empirical estimation covers only a small fraction of leaves, producing unstable mixture updates that collapse after one round whereas HBM  maintains stable prediction across mixing rounds (\cref{fig:baselines}), achieving the lowest validation loss over 10,000 training steps. 

% \cref{fig:baselines} and \cref{tab:robobrain} show that our method achieves the lowest validation loss over multiple mixing rounds and 10,000 training steps. 

% \cref{fig:step-advantage-robocasa} compares optimization trajectories rather than only their final values. At round six, the \textsf{Source} and \textsf{Static} trajectories indicate that approximately 10k and 29k additional steps, respectively, would be required to reach the prediction error achieved by \textsf{Valmix}. This shows that the method not only changes the final mixture, but also improves the rate at which target capability is acquired; the observed gap grows across rounds, consistent with cumulative sample-efficiency gains.

\section{Conclusion and Limitations}

We introduced \textsf{VALID}, a validation-aware data-mixing framework for physical-AI foundation model fine-tuning that combines semantic scenario leaves, prior anchoring, and hierarchical Bayesian effect estimates. Across driving and manipulation tasks, soft anchoring improves target performance over repeated mixing rounds with efficient scenario discovery, while direct validation matching is unstable and leads to overfitting. This approach is nevertheless limited by noisy, checkpoint-local hypergradient measurements. Confounded or sparse attributes due to lack of data restrict what the HBM can learn. Richer, better-connected corpora and active data curation are therefore promising future direction for achieving better effect of data mixing. 

% \newpage
\section{LLM Usage Statement}
We used ChatGPT for manuscript polishing and figure ideation, preliminary literature review. We also used Cursor with Claude models for code development for all tasks, and analysis of results from our method and baselines. As part of our methodology, we used Claude-Opus 4.8 to annotate datasets, with ablations using Gemini-4-argon and GPT-6-Astra. The authors take full responsibility for the paper’s content, implementation, and results.

%% file: sec/appendix2.tex
% \section{Appendix}\label{sec:appendix}
\newpage

\section*{LLM Usage Statement Extended}
This LLM usage statement expands on the statement in Page 9. 
We show various LLM ablations in our methodology, for which we used Gemini-4-argon, GPT-6-Astra, Claude-Opus 5.5 and Cosmos-Reason 8B models. We also use Cosmos-Reason 8B and Claude Opus 4.8 for attribute generation and data annotation for generating scenario leaves, and perform ablation on this using Gemini-4-argon and GPT-6-Astra. We also submitted our manuscript to Google Deepreview, but the results were not used to make any changes in the paper. We have attached a video discussing the pipeline and results. The part of the video that explains how VLM based attribute and leaf generation works was animated using ChatGPT. None of the showcased results from the tasks considered in the paper are modified using LLM in any manner. The authors take full responsibility for the paper’s content, implementation, and results. 

\section{Related works}\label[appendix]{app:related-works}

\begin{figure}
    \centering
    \includegraphics[width=\linewidth]{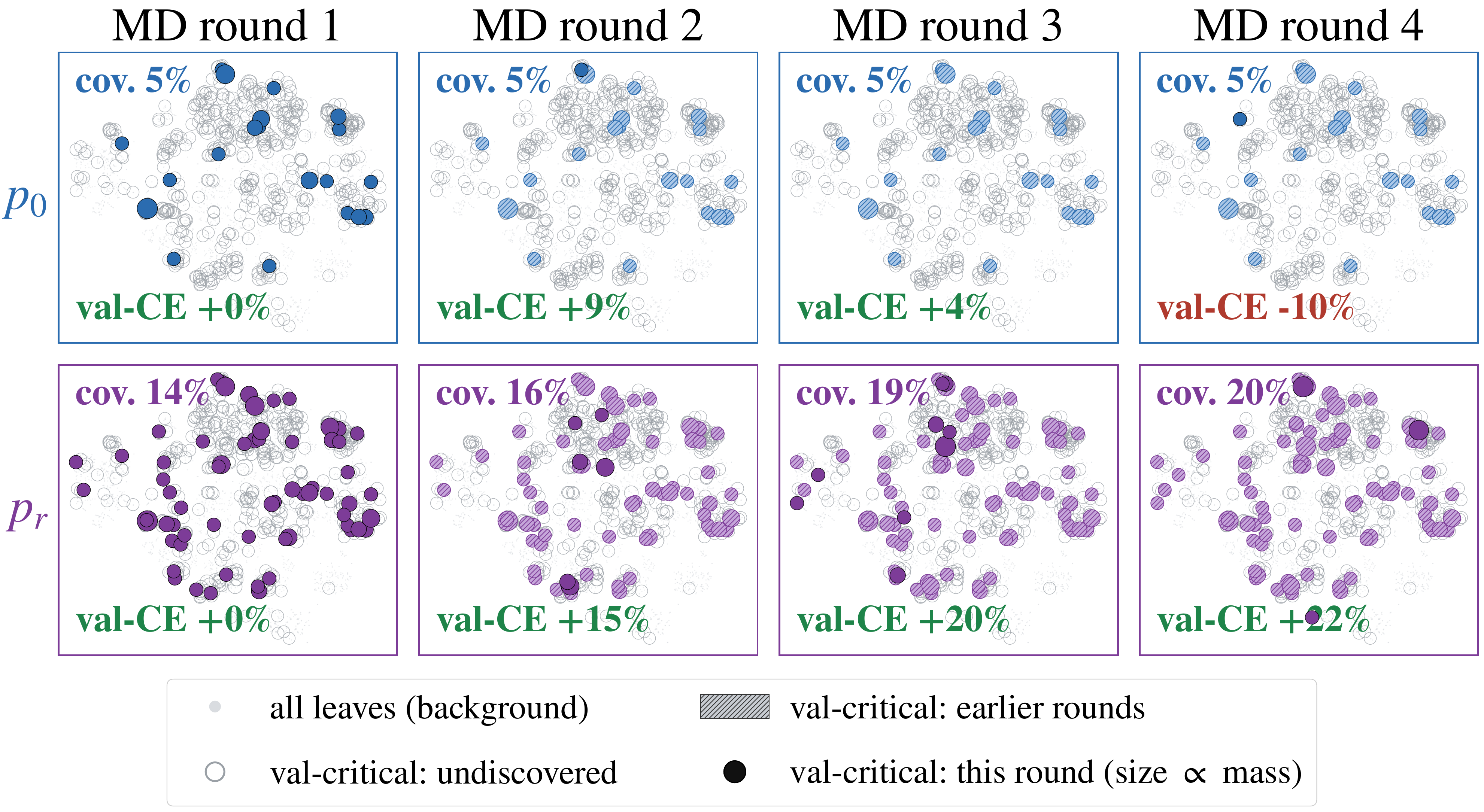}
    \caption{\textbf{Effect of prior on scenario coverage and performance in long-horizon mixing, AV task, 194k dataset.} T-SNE plot on leaf space visualizing discovery of validation critical leaves under nominal prior ($p_0$) and $p_r$ (\cref{eq:validation_oriented_prior}) for a single seed. $p_r$ promotes discovery, which in turn improves overall validation performance consistently over successive rounds of mixing (cumulative validation CE loss over rounds decreases with $p_r$ as opposed $p_0$). }
    \label{fig:tsne-discovery}
\end{figure}
\begin{table}[t]
\centering
\caption{\textbf{Dataset and mixing specifications across tasks.}
For AV, paired values denote the 39k / 194k setups, respectively.}
\label{tab:mixing-setups}
\small
\setlength{\tabcolsep}{8pt}
\renewcommand{\arraystretch}{1.2}
\begin{tabular}{@{}lccc@{}}
\toprule
Setting & \textbf{AV} & \textbf{RoboBrain}
& \textbf{LIBERO} \\
\midrule

% Attribute-value bins        & --- & --- & $27$ \\

Train set (clips)               & $39{,}244$ / $193{,}992$ 
                            & $4{,}799$ & $1{,}525$ \\
% Training frames             & --- & --- & $246{,}350$ \\
Val. set (clips)     & $1{,}600$ & $310$  & $13$ \\
Attributes  (\#)                & $15$ & $3$ & $7$ \\
Train leaves   (\#)                   & $1{,}639$ / $14{,}784$ & $82$ & $41$ \\
% Validation anchor frames    & --- & --- & $2{,}227$ \\
$B$ (clips)       & $1{,}000$/round & $4{,}799$ & $1{,}525$ \\
% Eval set  (clips/tasks)            & $2{,}400$ & $92$ & $3$ tasks \\
\bottomrule
\end{tabular}
\end{table}
We expand upon the discussion of related works here from \cref{sec:related-works}.

\textbf{Data mixing. }\citet{gualdoni2026dynamics,xie2026mad,shen2026bots} explore a multi-objective and multi modal data mixing formulation, where \citet{gualdoni2026dynamics} uses isolated source based probing as a proxy for gradients, as they find gradient based optimization to be a noisy influence estimator, whereas \citet{xie2026mad} performs shot data optimization and accounts for cross domain interactions. 
All of the above works are strictly applied in the context of fixed domains. 
\citet{li2026evoselect,ling2026diversity} analyze sample level optimization and reweighting for cases when data domains cannot be well defined using diversity as the metric of performance.  \citep{shen2026bots} proposes Bayesian task selection in reinforcement fine-tuning. \citep{verma2026bilevel} uses trajectory level influence for mixing in LLM applications using a trained proxy.  

\textbf{Environment learning \& Data stratification.}
Recently, \cite{wettig2025organize, chen2026data} investigated LLM pre-training data organization by topics and format, and noted that the two decompositions perform differently on different benchmarks, motivating our framework for optimizing data categorization. 
However, these works do not provide meaningful guidelines for how to select optimal data categorization for validation task. PRESENCE \citep{thakkar2023self} reweights pretraining samples
using self-influence, whereas MATES \citep{yu2024mates}
predicts reference-task influence from limited local probing. As we show with our work, for capability targeted validation, optimizing within a stable, reusable control space is more efficient than sample level optimization. 

The idea of data decomposition for efficient performance has been explored using environment learning, hierarchical stratification, scenarios conditioned on latent representations in practice \citep{keutchayan2023problem,carpentier2013toward,sohoni2020no,hosseini2023fair,creager2021environment}, and information bottleneck theory, and optimal learning in principle \citep{tishby2000information,agarwal2025aggregating}. Computational limitations prevent simultaneous exploration of data decomposition and mixing as the joint optimization, which \citet{li2026evoselect} mitigate by performing  sample-level subset-selection and optimization using optimal transport theory and importance sampling, and remove domain selection altogether. As we show with our work, for capability targeted validation, optimizing within a stable, reusable control space is more efficient than sample level optimization. We overcome the computational bottleneck of joint optimization with our sequential optimization paradigm.

\paragraph{Data mixing and curation for robotics and physical AI.}
Prior work optimizes robot training data through domain reweighting, targeted retrieval, and demonstration selection. ReMix \citep{hejna2025remix} learns domain weights through distributionally robust optimization, while Importance Weighted Retrieval \citep{xie2025iwr} retrieves demonstrations using estimated target-to-prior density ratios. Performance-aware methods instead estimate how training data affects a target policy: DataMIL \citep{dass2026datamil} uses datamodels with a target-demonstration loss, CUPID \citep{agia2025cupid} attributes closed-loop returns to demonstrations, and QoQ \citep{lee2026qoq} combines validation-directed influence with trajectory-level aggregation. ATHENA \citep{xu2026athena} accelerates influence estimation for multitask billion-parameter VLAs, while RoboDrop \citep{xu2026robodrop} filters demonstrations using validation-gradient compatibility during post-training. Complementary approaches exploit reusable behavioral structure, as in SIEVE \citep{wu2026sieve}, or combine VLM task proposals with predictive attribution to guide iterative collection, as in GUILD \citep{dass2026guild}.

For autonomous driving, MOSAIC \citep{dimlioglu2026scaling} allocates additional clips across geographic or semantic clusters using pilot-fitted scaling curves, while AutoScale \citep{ruan2026autoscale} iteratively reweights scene clusters and retrieves synthetic data using evaluation feedback. These works establish the value of target-aware data composition across robotics and driving. We study repeated allocation over interpretable scenario leaves under a limited influence-measurement budget, combining hierarchical sharing across scenario attributes with leaf-specific effects and a softly validation-anchored prior.
% \paragraph{Validation dataset construction.}
% \citet{kuang2026atomic} investigates train and test dataset design for matching task difficulty using LLM based data generation. 
\definecolor{goodgreen}{RGB}{92,170,20}
\definecolor{badred}{RGB}{255,30,20}
\definecolor{warnorange}{RGB}{200,145,0}

\begin{table*}[t]
\centering
\caption{Comparison with existing data-mixing and data-selection methods.}
\label{tab:scoping}
\small
\renewcommand{\arraystretch}{1.25}
\setlength{\tabcolsep}{5pt}
\begin{tabularx}{\textwidth}{@{}
    >{\raggedright\arraybackslash}p{0.17\textwidth}
    *{5}{>{\raggedright\arraybackslash}X}
@{}}
\toprule
\textbf{Method} &
\textbf{Mixing Units} &
\textbf{Validation Objectives} &
\textbf{Scaling-Law Assumption} &
\textbf{Influence Estimation} &
\textbf{Data-Quality Handling} \\
\midrule
Aioli &
Fixed domains &
Single (CE) &
Power law &
Scaling-law fitting &
Not explicit \\
\midrule
Data Mixing Laws &
Fixed domains &
Single (CE) &
Power law &
Scaling-law fitting &
Not explicit \\
\midrule
DynaMiCS &
Fixed domains &
Multiple &
None &
One-step probing &
Implicit \\
\midrule
Self-Influence Guided Reweighting &
Adaptive sample weights &
None (training loss only) &
None &
Self-gradients over final layers &
Implicit \\
\midrule
MATES &
Adaptive sample weights &
Single loss &
None &
Probing followed by datamodel prediction &
Implicit \\
\midrule
\textbf{VALID (ours)} &
Semantic scenario leaves &
Multiple &
None &
Validation-directed hypergradients with hierarchical prediction &
Implicit through validation influence \\
\bottomrule
\end{tabularx}
\end{table*}

\section{VQA based annotation for labeling scenario leaves}\label[appendix]{app:taxonomy}
\begin{figure}
    \centering
    \includegraphics[width=\linewidth]{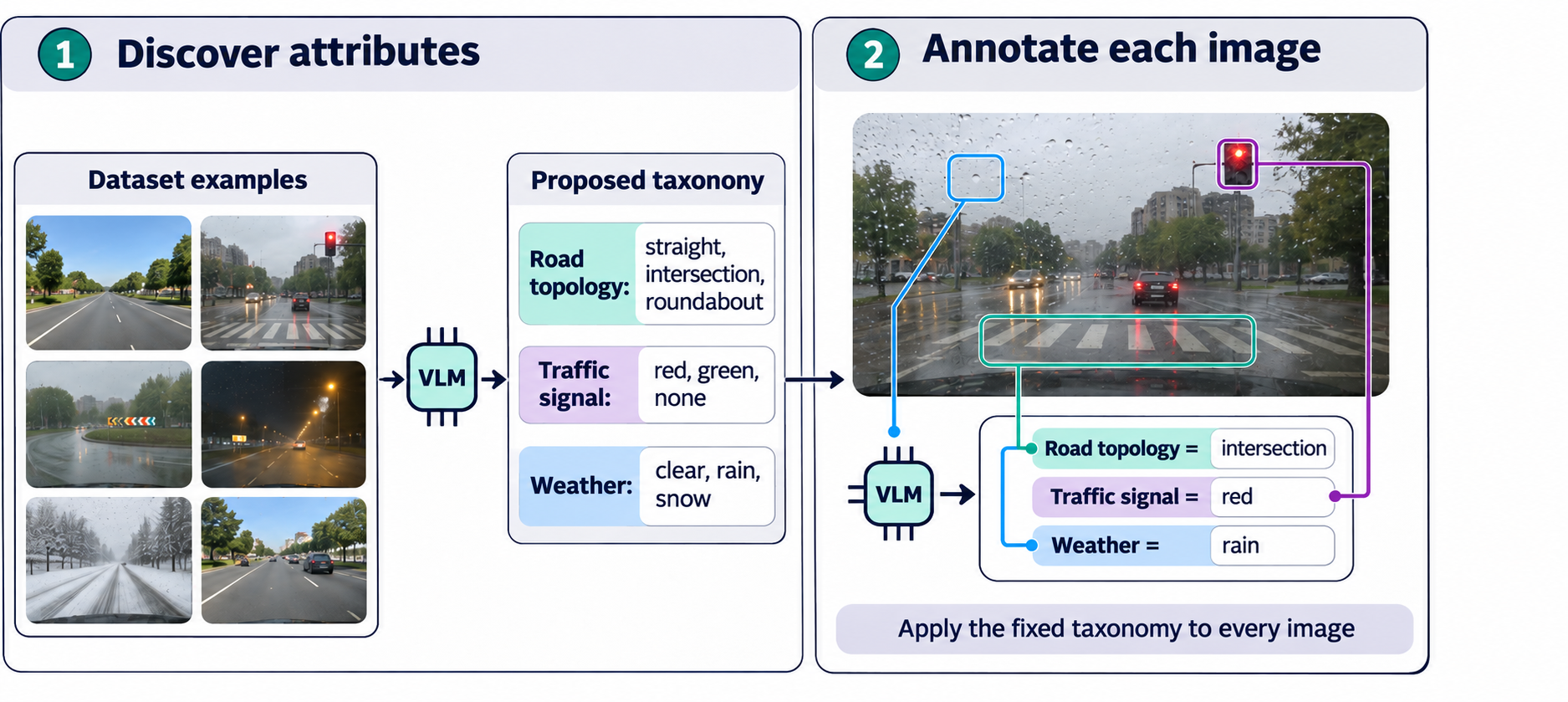}
    \caption{Example of VLM based VQA for proposing attributes using the dataset and annotating each datapoint to construct the distribution of leaves for the scenario.}
    \label{fig:vqa-demo}
\end{figure}
We first use the dataset to propose attributes. For AV task, we used \textsf{Cosmos-Reason 8B} VLM for high-throughput batched inference, for manipulation tasks we use \textsf{Claude Opus 4.8}. 

Next, we annotate each clip with scene attributes by posing the task as closed-vocabulary VQA. 

\textbf{Attribute annotation per clip.} For each clip we sample a short sequence of frames and present them to the model under a fixed scenario taxonomy of roughly fifteen categorical attribute axes, e.g., road topology, lane configuration, road markers, traffic signs, temporary-change type and position, the central traffic participant's type, relative position, and longitudinal/lateral/global behavior, the ego vehicle's global behavior and lane position, weather type and intensity, and time of day. Each axis is constrained to a predefined set of allowed values. Rather than free-form captions, the model is instructed to emit a single structured JSON object with one entry per axis, each reporting the selected value(s), a self-assessed confidence score, and a short free-text ``evidence" justification grounding the choice in the observed frames. 

Model outputs are parsed robustly so that noisy generations still yield valid, schema-conformant labels. Inference is sharded across the full corpus (hundreds of thousands of clips) for speed.  The per-clip labels are  flattened into per-axis label maps and the cross-product of these axis labels then defines the fine-grained \textit{scenario leaves }that drive our downstream data-mixing taxonomy. \cref{fig:vqa-demo} visualizes VLM based VQA for annotation. 

\section{Attribute to leaf projection}\label[appendix]{app:attribute-space-projection}

\paragraph{Validation anchoring in attribute space.}
Equation~(5) describes anchoring to a distribution
over leaves. Here we detail the corresponding
construction when validation information is
specified through attribute marginals. The
resulting prior $p_r$
remains as a distribution over training leaves.

Let $q_a$ denote the validation distribution over
the $M_a$ buckets of attribute $a$. Define
\begin{equation}
\begin{aligned}
  \Pi_a&\in\{0,1\}^{M_a\times|\mathcal{Z}|},\\
  (\Pi_a)_{kz}
  &=\mathbf{1}\{\text{leaf }z
      \text{ belongs to bucket }k\}.
\end{aligned}
\end{equation}
For a leaf mixture $p$, the corresponding
attribute marginal is
\begin{equation}
  (\Pi_a p)_k
  =\sum_{z\in\mathcal{Z}}(\Pi_a)_{kz}p_z.
\end{equation}

Because attribute marginals do not uniquely
determine leaf probabilities, we use the base
mixture $p_0$ to regularize this mapping:
\begin{equation}
\begin{aligned}
  p_r\in\operatorname*{arg\,min}_{
    p\in\Delta^{|\mathcal{Z}|}}
  \;&\mathrm{KL}(p\|p_0)\\
  &+\lambda
  \sum_{a\in\mathcal{A}_{\mathrm{prior}}}
  \mathrm{KL}(q_a\|\Pi_a p).
\end{aligned}
\label{eq:attribute_anchor}
\end{equation}
The first term keeps the leaf mixture close to
$p_0$; the second encourages its attribute
marginals to approach those of validation.
We solve this convex
objective numerically.

\textbf{Note.} Unlike \cref{eq:validation_oriented_prior}, the second term compares distributions
in attribute space: the leaf-space anchor $p^*$ is
replaced by the validation attribute marginal $q_a$,
and the leaf mixture $p$ is replaced by its induced
attribute marginal $\Pi_a p$, summed over the selected
attributes. The optimization variable $p$ and the
resulting prior $p_r$ remain distributions over leaves.

\section{Budget constrained rare mode sampling}\label[appendix]{app:rare-sample}

A limited hypergradient budget can leave rare leaves
entirely unobserved, regardless of their relevance to
validation performance. The following result quantifies
this coverage limitation.

\paragraph{Proposition (Rare-leaf coverage).}
Suppose $B$ clips are sampled independently from the
base training distribution, whose induced leaf
probabilities are $p_0$. Let $N_z$
denote the number of sampled clips belonging to a leaf $z$.
Then
\begin{equation}
\begin{aligned}
  \Pr(N_z \ge 1)
  &= 1-(1-p_{0,z})^B \\
  &\le \min\{1,Bp_{0,z}\}.
\end{aligned}
\label{eq:rare_leaf_coverage}
\end{equation}
Consequently, if $p_{0,z}\le\varepsilon/B$, the
probability of observing this leaf is at most
$\varepsilon$.

\paragraph{Proof.}
Each draw misses leaf $z$ with probability
$1-p_{0,z}$. Independence implies that all $B$ draws
miss it with probability $(1-p_{0,z})^B$, giving
the equality. By the union bound, the probability
that at least one draw belongs to $z$ is at most
$Bp_{0,z}$.
\hfill$\square$

\paragraph{Budget required for discovery.}
For $0<p_{0,z}<1$, observing leaf $z$ with probability
at least $1-\delta$ requires
\begin{equation}
  B \ge
  \frac{\log(1/\delta)}
       {-\log(1-p_{0,z})}.
\end{equation}
For rare leaves, $-\log(1-p_{0,z})\approx p_{0,z}$,
so the required budget scales approximately as
\begin{equation}
  B \gtrsim
  \frac{\log(1/\delta)}{p_{0,z}}.
\end{equation}
Thus, the budget needed to discover a leaf grows
inversely with its sampling probability.

\paragraph{Implication for validation anchoring.}
Under the anchored acquisition distribution $p_r$ (\cref{eq:validation_oriented_prior}), 
the same argument gives
\begin{equation}
  \Pr(N_z\ge1)=1-(1-p_{r,z})^B.
\end{equation}
Whenever $\lambda>0$ and $p_z^*>p_{0,z}$, anchoring
increases the probability of observing leaf $z$
at the same budget. This improves access to
validation-relevant leaves that are rare under
the natural training distribution.

\section{Training details for the Hierarchical Bayesian Model}
\label{app:training}

The hierarchical Bayesian model (HBM) estimates leaf
effects by combining each leaf's observations with
information from leaves that share its attributes.
We first summarize the observations, then fit the
variances, and finally estimate attribute and leaf effects.

\subsection{Data and notation}

We observe hypergradients $h_i\in\mathbb{R}$ for
$i=1,\dots,D$, where item $i$ belongs to leaf
$z(i)\in\mathcal{Z}$. Here, $\mathcal{Z}$ contains
all scenario leaves in the training corpus.
Define
\begin{align}
  n_z&=\#\{i:z(i)=z\},\\
  \mathcal{Z}_{\mathrm{obs}}
  &=\{z\in\mathcal{Z}:n_z>0\}.
\end{align}
All leaf-level vectors and matrices below follow
a fixed ordering of $\mathcal{Z}_{\mathrm{obs}}$.

Let $\mathcal{A}$ be the attribute set, with
$A=|\mathcal{A}|$. For example, RoboBrain uses
attributes such as \texttt{skill}, \texttt{object},
and \texttt{source}. Attribute $a$ has $M_a$ buckets.
Its indicator matrix is
\begin{align}
  Z_a
  &\in\{0,1\}^{|\mathcal{Z}_{\mathrm{obs}}|\times M_a},\\
  (Z_a)_{zk}
  &=
  \begin{cases}
    1,&\text{if leaf }z\text{ belongs to bucket }k,\\
    0,&\text{otherwise}.
  \end{cases}
\end{align}
Each row selects exactly one bucket. Its effect
is $\beta_{a,k}$, and we collect the effects into
\begin{equation}
  \bm{\beta}_a
  =(\beta_{a,1},\dots,\beta_{a,M_a})^\top.
\end{equation}

\subsection{Generative model (priors)}

Each hypergradient is a noisy observation of
its leaf's mean:
\begin{equation}
  h_i\mid\mu_{z(i)}
  \sim\mathcal{N}(\mu_{z(i)},\sigma^2).
  \label{eq:item}
\end{equation}
Observations are independent given the leaf means
and noise variance.

Each leaf mean combines a global intercept,
shared attribute effects, and a leaf residual:
\begin{equation}
  \mu_z
  =\alpha+\sum_{a\in\mathcal{A}}\beta_{a,k}+u_z.
  \label{eq:mean}
\end{equation}
For each attribute $a$, $k$ selects the bucket
containing leaf $z$, so $(Z_a)_{zk}=1$.
Equivalently, its contribution is
$\sum_{k=1}^{M_a}(Z_a)_{zk}\beta_{a,k}$.

We use independent Gaussian priors:
\begin{align}
  \beta_{a,k}
  &\overset{\mathrm{iid}}{\sim}
    \mathcal{N}(0,\tau_a^2),
    \quad k=1,\dots,M_a,
    \label{eq:beta}\\
  u_z
  &\overset{\mathrm{iid}}{\sim}
    \mathcal{N}(0,\tau_l^2).
    \label{eq:u}
\end{align}
Bucket effects share the same variance within
each attribute. All attribute effects and leaf
residuals are mutually independent.
We use a flat prior for the intercept:
\begin{equation}
  p(\alpha)\propto1.
  \label{eq:alpha}
\end{equation}

The variance $\tau_a^2$ controls the size of
attribute $a$'s bucket effects, while $\tau_l^2$
controls the size of leaf residuals. Collect these
variances and the observation noise into
\begin{equation}
  \bm{\vartheta}
  =\big(\sigma^2,\tau_l^2,
    (\tau_a^2)_{a\in\mathcal{A}}\big)^\top.
\end{equation}
We use $\mu_z$ for the unknown leaf mean and
$\widehat{\mu}_z$ for its posterior estimate.

\subsection{Summarizing observations by leaf}

For each observed leaf, compute
\begin{equation}
  \bar{h}_z
  =\frac{1}{n_z}\sum_{i:z(i)=z}h_i.
\end{equation}
Under \eqref{eq:item},
\begin{equation}
  \bar{h}_z\mid\mu_z
  \sim\mathcal{N}
  \left(\mu_z,\frac{\sigma^2}{n_z}\right).
\end{equation}
Thus, leaves with more observations have
more precise sample means.

We also retain the variation within leaves:
\begin{align}
  S_{\mathrm{w}}
  &=\sum_{z\in\mathcal{Z}_{\mathrm{obs}}}
    \sum_{i:z(i)=z}(h_i-\bar{h}_z)^2,\\
  \nu_{\mathrm{w}}
  &=D-|\mathcal{Z}_{\mathrm{obs}}|.
\end{align}
The counts, means, and $S_{\mathrm{w}}$ retain
the information needed to fit the Gaussian model.
Repeated observations within leaves help distinguish
observation noise $\sigma^2$ from leaf variation
$\tau_l^2$. If every leaf has only one observation,
these two variances cannot be separated.

Let $\bar{\bm{h}}$ collect the leaf means, and
let $\bm{1}$ be the all-ones vector of the same
length.

\subsection{Fitting the variances}

We fit $\bm{\vartheta}$ using restricted maximum
likelihood (REML), which accounts for estimating
the intercept when fitting the variances.

\paragraph{Covariance between leaf means.}
Averaging over the attribute effects and leaf
residuals gives
\begin{equation}
  \bar{\bm{h}}\mid\alpha,\bm{\vartheta}
  \sim\mathcal{N}
  \big(\alpha\bm{1},V(\bm{\vartheta})\big).
\end{equation}
Define
\begin{equation}
  \Sigma_\epsilon
  =\operatorname{diag}_{z\in\mathcal{Z}_{\mathrm{obs}}}
    \left(\frac{\sigma^2}{n_z}\right).
\end{equation}
Then
\begin{align}
  V(\bm{\vartheta})
  &=\Sigma_\epsilon
    +\sum_{a\in\mathcal{A}}\tau_a^2Z_aZ_a^\top
    \notag\\
  &\quad+\tau_l^2I_{|\mathcal{Z}_{\mathrm{obs}}|}.
  \label{eq:V}
\end{align}
Leaves that share a bucket share an attribute
effect, producing the covariance terms
$Z_aZ_a^\top$. The other terms describe independent
leaf variation and observation noise.

\paragraph{Fitting objective.}
For fixed variances, the intercept estimate is
\begin{align}
  \widehat{\alpha}(\bm{\vartheta})
  &=\frac{\bm{1}^\top V^{-1}\bar{\bm{h}}}
          {\bm{1}^\top V^{-1}\bm{1}},\\
  \bm{r}
  &=\bar{\bm{h}}
    -\widehat{\alpha}(\bm{\vartheta})\bm{1},
\end{align}
where $V=V(\bm{\vartheta})$.
Ignoring constants, the REML objective combines
variation between leaves,
\begin{align}
  \mathcal{L}_{\mathrm{btw}}(\bm{\vartheta})
  &=\frac12\Big[
      \log\det V
      +\log(\bm{1}^\top V^{-1}\bm{1})
      \notag\\
  &\qquad\quad+\bm{r}^\top V^{-1}\bm{r}
    \Big],
  \label{eq:btw}
\end{align}
with variation within leaves,
\begin{equation}
  \mathcal{L}_{\mathrm{wth}}(\bm{\vartheta})
  =\frac12\left[
    \nu_{\mathrm{w}}\log\sigma^2
    +\frac{S_{\mathrm{w}}}{\sigma^2}
  \right].
  \label{eq:wth}
\end{equation}
The logarithmic correction in
\eqref{eq:btw} accounts for fitting the intercept.
The within-leaf term is zero when
$\nu_{\mathrm{w}}=0$.

We fit the variances by minimizing the sum:
\begin{align}
  \mathcal{L}_{\mathrm{REML}}
  &=\mathcal{L}_{\mathrm{btw}}
    +\mathcal{L}_{\mathrm{wth}},\\
  \widehat{\bm{\vartheta}}
  &\in\operatorname*{arg\,min}_{\bm{\vartheta}>0}
    \mathcal{L}_{\mathrm{REML}}(\bm{\vartheta}).
  \label{eq:reml}
\end{align}

\paragraph{Numerical optimization.}
We optimize log variances,
\begin{equation}
  \bm{\vartheta}=\exp(\bm{\psi}),
  \qquad
  \bm{\psi}\in\mathbb{R}^{A+2},
\end{equation}
to keep all variances positive.
We compute a Cholesky factorization $V=CC^\top$
and use linear solves for terms involving
$V^{-1}$, with
\begin{equation}
  \log\det V=2\sum_j\log C_{jj}.
\end{equation}
Invalid evaluations receive a large penalty.
We run L-BFGS-B from one initialization scaled
to the observed variance and six random restarts,
keeping the solution with the lowest objective.

\subsection{Estimating attribute and leaf effects}

We now hold the fitted variances fixed and estimate
the intercept, bucket effects, and leaf residuals.
The resulting posterior uncertainty is conditional
on these fitted variances.

Order the attributes as $a_1,\dots,a_A$ and stack
the coefficients:
\begin{equation}
  \bm{\phi}
  =\big(\alpha;\bm{\beta}_{a_1};
    \dots;\bm{\beta}_{a_A};\bm{u}\big).
\end{equation}
Their design matrix is
\begin{equation}
\begin{aligned}
  M=\big[&
    \bm{1}\mid Z_{a_1}\mid\cdots\\
    &\mid Z_{a_A}
    \mid I_{|\mathcal{Z}_{\mathrm{obs}}|}
  \big].
\end{aligned}
\end{equation}
It has $|\mathcal{Z}_{\mathrm{obs}}|$ rows and
\begin{equation}
  d_\phi
  =1+\sum_{a\in\mathcal{A}}M_a
    +|\mathcal{Z}_{\mathrm{obs}}|
\end{equation}
columns. The leaf means are $M\bm{\phi}$.

The observation weights are
\begin{equation}
  W=\operatorname{diag}_{z\in\mathcal{Z}_{\mathrm{obs}}}
    \left(\frac{n_z}{\widehat{\sigma}^2}\right).
\end{equation}
Leaves with more observations receive larger weights.
The prior penalties are
\begin{align}
  P_a&=(\widehat{\tau}_a^2)^{-1}I_{M_a},\\
  P_l&=(\widehat{\tau}_l^2)^{-1}
       I_{|\mathcal{Z}_{\mathrm{obs}}|},\\
  \Lambda
  &=\operatorname{blkdiag}
    (0,P_{a_1},\dots,P_{a_A},P_l).
\end{align}
The zero entry leaves the intercept unpenalized.
Smaller fitted variances impose stronger penalties
on the corresponding effects.

Below, posterior expectations and covariances
condition on the data and fitted variances.
Henderson's mixed-model equations give
\begin{align}
  Q&=M^\top WM+\Lambda,
  \label{eq:A}\\
  \widehat{\bm{\phi}}
  &=Q^{-1}M^\top W\bar{\bm{h}},
  \label{eq:phimean}\\
  \operatorname{Cov}(\bm{\phi})
  &=Q^{-1}.
  \label{eq:phicov}
\end{align}
We evaluate these expressions using linear solves.
A small $\widehat{\tau}_a^2$ pulls attribute
$a$'s effects toward zero; a larger value allows
greater differences between its buckets.

\paragraph{Leaf estimates.}
Let $\bm{c}_z=M_{z,\cdot}$ select the coefficients
for leaf $z$. Its estimated mean and uncertainty are
\begin{align}
  \widehat{\mu}_z
  &=\mathbb{E}[\mu_z]
   =\bm{c}_z\widehat{\bm{\phi}},
  \label{eq:muleaf}\\
  v_z
  &=\operatorname{Var}(\mu_z)
   =\bm{c}_zQ^{-1}\bm{c}_z^\top.
\end{align}
The intercept estimate is
$\widehat{\alpha}=\widehat{\phi}_1$.

\paragraph{Effect of sample count.}
To see how observations and shared attributes
combine, temporarily hold the intercept and
attribute effects fixed. Their prediction is
\begin{equation}
  f_z=\alpha+\sum_{a\in\mathcal{A}}\beta_{a,k},
\end{equation}
where $k$ selects leaf $z$'s bucket for each
attribute.

The conditional leaf estimate is a weighted
average of this prediction and its observed mean:
\begin{align}
  \mathbb{E}[
    \mu_z\mid\bar{h}_z,f_z,\widehat{\bm{\vartheta}}
  ]
  &=(1-\kappa_z)f_z+\kappa_z\bar{h}_z,\\
  \kappa_z
  &=\frac{n_z\widehat{\tau}_l^2}
          {\widehat{\sigma}^2
           +n_z\widehat{\tau}_l^2}.
\end{align}
With fewer observations, the estimate relies
more on shared attributes. With more observations,
it relies more on the leaf's own mean.

Holding $f_z$ fixed, the residual variance is
\begin{equation}
\begin{aligned}
  &\operatorname{Var}[
    u_z\mid\bar{h}_z,f_z,\widehat{\bm{\vartheta}}
  ]\\
  &\qquad=
  \left(
    \frac{n_z}{\widehat{\sigma}^2}
    +\frac{1}{\widehat{\tau}_l^2}
  \right)^{-1}.
\end{aligned}
\end{equation}
The full variance $v_z$ also includes uncertainty
in the shared effects.

\subsection{Derived quantities}

\paragraph{Variance shares.}
We summarize the relative sizes of attribute
and leaf effects using
\begin{align}
  S_\tau
  &=\sum_{a\in\mathcal{A}}\widehat{\tau}_a^2
    +\widehat{\tau}_l^2,\\
  g_a&=\frac{\widehat{\tau}_a^2}{S_\tau},\\
  g_{\mathrm{leaf}}
  &=\frac{\widehat{\tau}_l^2}{S_\tau}.
\end{align}
These shares compare fitted variances; they
do not directly measure the fraction of observed
variation explained by each attribute.

\paragraph{Bucket effects.}
If coefficient $j$ represents bucket $k$ of
attribute $a$, then
\begin{align}
  \widehat{\beta}_{a,k}
  &=\widehat{\phi}_j,\\
  \operatorname{sd}(\beta_{a,k})
  &=\sqrt{(Q^{-1})_{jj}}.
\end{align}

\paragraph{Leaf scores.}
Before mixing, we center and scale the estimated
means across observed leaves:
\begin{align}
  \bar{\mu}
  &=\frac{1}{|\mathcal{Z}_{\mathrm{obs}}|}
    \sum_{z\in\mathcal{Z}_{\mathrm{obs}}}
    \widehat{\mu}_z,\\
  s_\mu^2
  &=\frac{1}{|\mathcal{Z}_{\mathrm{obs}}|}
    \sum_{z\in\mathcal{Z}_{\mathrm{obs}}}
    (\widehat{\mu}_z-\bar{\mu})^2,\\
  \mathrm{score}_z
  &=\frac{\widehat{\mu}_z-\bar{\mu}}{s_\mu}.
\end{align}
Here $s_\mu$ measures differences between the
estimated means, not their uncertainty.
If $s_\mu=0$, all observed-leaf scores are zero.

\paragraph{Prediction for held-out leaves.}
For the held-out-leaf evaluation, we fit the model using
only the training folds. We predict each held-out leaf
using the fitted intercept and shared attribute effects:
\begin{equation}
  \widehat{\mu}_z
  = \widehat{\alpha}
    + \sum_{a\in\mathcal{A}}\widehat{\beta}_{a,k},
\end{equation}
where, for each attribute $a$, $k$ denotes the bucket
containing leaf $z$. Since no hypergradients from this
leaf enter fitting, its independent residual $u_z$
has posterior mean zero. An attribute bucket absent
from the training folds likewise contributes zero
under its zero-mean prior.

\section{Ablations on $\lambda,\eta$}
\begin{figure}
    \centering
    \includegraphics[width=\linewidth]{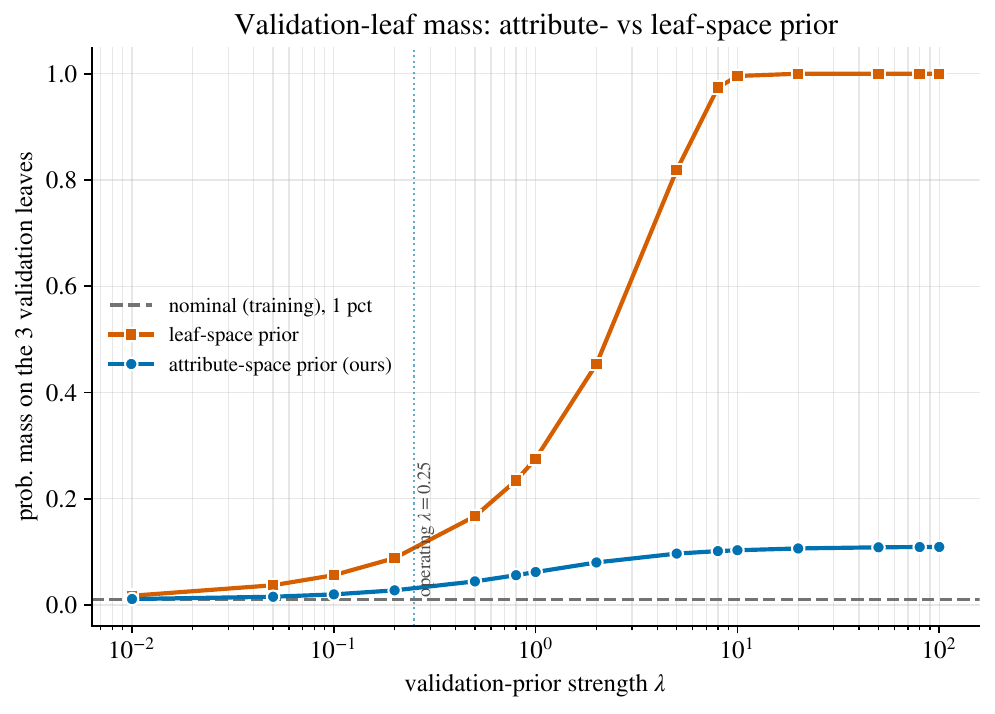}
    \caption{Probability of sampling from validation distribution visualized as a function of $\lambda$ for prior anchoring w.r.t $p_{\mathrm{val,l}}$ versus $p_{\mathrm{val,a}}$.}
    \label{fig:val-mass-change}
\end{figure}

\begin{figure*}
    
    \includegraphics[width=0.3\linewidth]{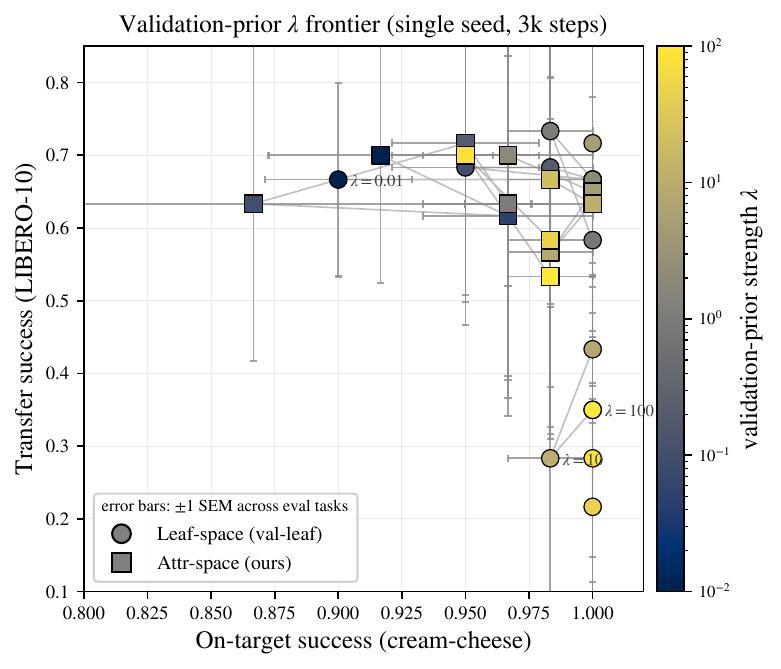}
    \includegraphics[width=0.32\linewidth]{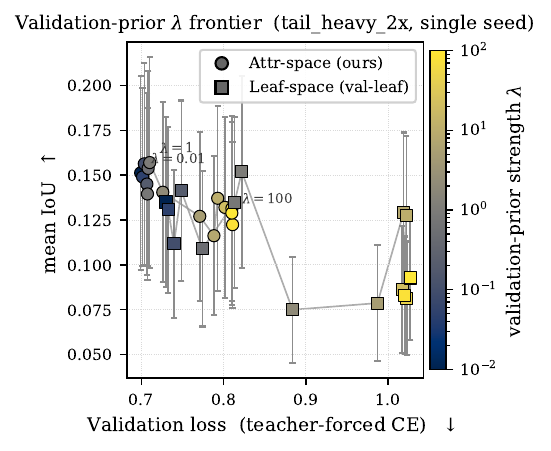}
    \includegraphics[width=0.3\linewidth]{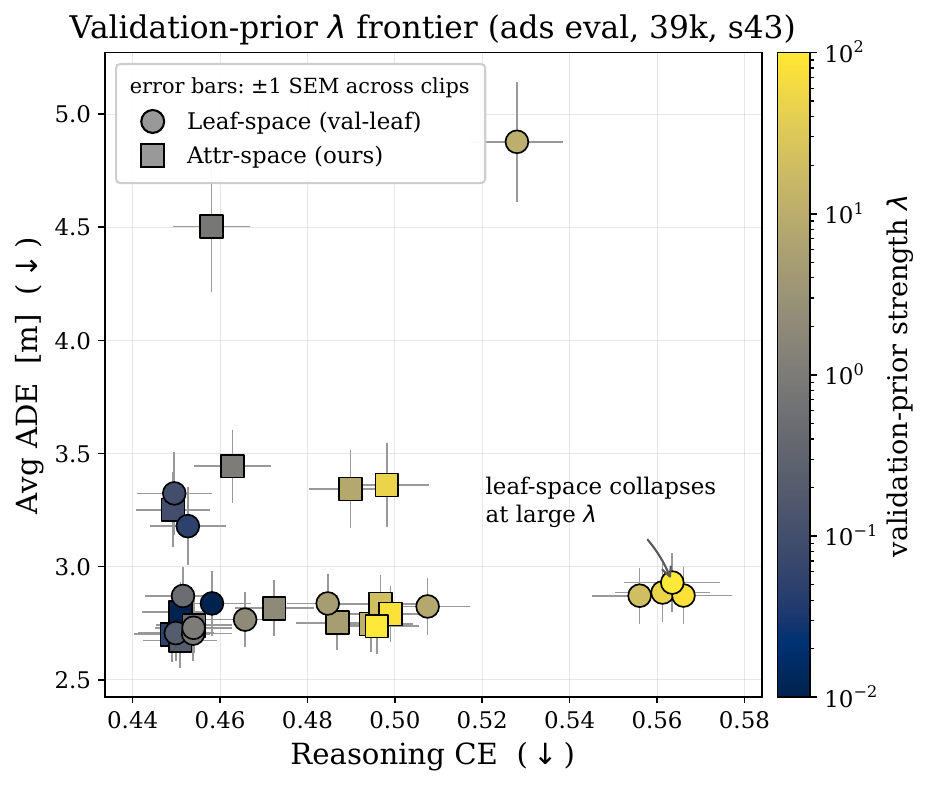}
    \caption{$\lambda$ ablations on all tasks, with prior anchoring in attribution and leaf space.}
    \label{fig:lambda-ablation}
\end{figure*}

\label[appendix]{app:lambda-ablation}
\cref{fig:lambda-ablation} shows ablation on $\lambda$ for all tasks, and \cref{fig:val-mass-change} visualizes probability of sampling from validation distribution with increasing $\lambda$ for both variants of prior.

As \cref{fig:val-mass-change} shows, leaf anchoring assigns more probability to validation leaves than attribute anchoring, yet this greater exposure does not yield proportional downstream gains. Overall, attribute space anchoring is more robust to $\lambda$ ablations as it generalizes better hence shows lesser dispersion with $\lambda$. These results highlight the importance of the anchoring space: attribute-level anchoring can increase exposure to validation-relevant concepts while preserving scenario diversity beyond the observed validation leaves. 

We freeze $\eta$ in our experiments. Within a very small range, effect of $\eta$ can be counter-acted by the data mixing induced shift. But for larger magnitudes, increasing $\eta$ increases the degree of distribution shift within a single round of mixing, which we found to be unsustainable, high $\eta>1$ tends to overfit (and has a similar effect as high values of $\lambda$). As a part of our future work, we will explore scheduling rates for $\eta$ across mixing rounds. 

\section{Experimental setup details}\label[appendix]{app:experimental-setup}
Below we discuss task specific experimental details such as description of attributes and the overall training pipeline. \cref{tab:av_table_attribute,tab:libero-attribute,tab:robobrain-attribute} shows a list of attributes with their probability of occurence under nominal training distribution. 

\subsection{Robobrain}\label[appendix]{app:robobrain}

All runs fine-tune a fresh LoRA adapter (rank~64, $\alpha{=}16$, dropout~0.05) on the
language model of the RoboBrain VLM (Qwen2.5-7B $+$ SigLIP-so400m), with the base model
frozen and an assistant-only bounding-box cross-entropy loss. We use a microbatch of~1 with
gradient accumulation of~16 (effective batch size~16) in BF16, and a peak learning rate of
$1\times10^{-5}$ with a \emph{cosine schedule and a linear warmup over the first $3\%$ of
steps}, decaying to $\approx 0$ by the end of each round. The data loader draws examples via
a \texttt{WeightedRandomSampler} over an external per-example weight table, which is the only
object the mixer rewrites between rounds.

Mixing proceeds in rounds, and \emph{each round is
one full epoch} over the $4{,}799$-clip training pool ($4799/16 \approx 300$ steps). We first
train a shared \emph{16-step warmstart checkpoint} ($\approx 5\%$ of an epoch) that all methods
initialize from. \textbf{Round~1} runs $310$ steps from that checkpoint ($16+310 = 326$ steps,
$\approx$ one epoch), producing the first mixture-adapted adapter; \textbf{Round~2} runs a further $326$
steps ($\approx$ one more epoch) initialized from the round-1 adapter but with a \emph{fresh
optimizer and a fresh cosine schedule}, so the new mixture is trained under a clean annealing
cycle. Reported numbers use the round-2 adapters, averaged over 3 seeds.
\paragraph{Validation-set composition.}
 We construct target distribution
over leaves: \textsc{tail-heavy}
($p_z \propto 1/\mathrm{freq}(z)$, i.e.\ inverse-frequency, placing most mass on the
rarest skill--object combinations). We draw $x{=}310$ clips (and a $2\times$ variant, $620$)
via largest-remainder allocation with within-leaf sampling without replacement. The tail-heavy
set is deliberately far from the training distribution: an average tail-heavy clip lands in a
leaf the training distribution visits only $\approx 0.27\%$ of the time ($\sim$10$\times$ rarer
than uniform-over-leaves).

\begin{table}[t]
\centering
\caption{\textbf{Baseline comparison, Robobrain task (\texttt{uniform\_x}).} Mean $\pm$ std over three seeds. bold: best baseline, underline: second best.}
\label{tab:robobrain-uniform}
\begingroup
\scriptsize
\setlength{\tabcolsep}{2.5pt}
\renewcommand{\arraystretch}{1.15}
\resizebox{\columnwidth}{!}{%
\begin{tabular}{@{}lccc@{}}
\toprule
% \multicolumn{4}{c}{\texttt{uniform\_x} (leaf-uniform eval)} \\
% \cmidrule(lr){1-4}
Method & Val loss $\downarrow$ & mIoU $\uparrow$ & Acc@.25 $\uparrow$ \\
\midrule
\textbf{VALID}
& $0.671\,\pm\,0.001$
& $\mathbf{0.162\,\pm\,0.003}$
& $\mathbf{0.309\,\pm\,0.006}$ \\
DynaMiCS
& $0.673\,\pm\,0.001$
& $0.155\,\pm\,0.006$
& $0.269\,\pm\,0.012$ \\
Clip mixing
& $\mathbf{0.670\,\pm\,0.001}$
& $0.146\,\pm\,0.007$
& $0.280\,\pm\,0.011$ \\
Static
& \underline{$0.671\,\pm\,0.001$}
& \underline{$0.161\,\pm\,0.004$}
& $0.298\,\pm\,0.011$ \\
Source ($\lambda=0$)
& $0.761\,\pm\,0.002$
& $0.060\,\pm\,0.005$
& $0.086\,\pm\,0.017$ \\
\midrule
\multicolumn{4}{c}{\textbf{Ablations}} \\
\midrule
Val-leaf
& $0.676\,\pm\,0.001$
& $0.153\,\pm\,0.002$
& $0.295\,\pm\,0.012$ \\
Val-fixed (attr.)
& $0.673\,\pm\,0.001$
& $0.157\,\pm\,0.003$
& $0.285\,\pm\,0.007$ \\
Val-fixed (leaf)
& $0.678\,\pm\,0.002$
& $0.159\,\pm\,0.008$
& \underline{$0.309\,\pm\,0.016$} \\
Val-match
& $0.910\,\pm\,0.002$
& $0.118\,\pm\,0.001$
& $0.216\,\pm\,0.005$ \\
% Val-HG
% & $0.888\,\pm\,0.002$
% & $0.117\,\pm\,0.003$
% & $0.212\,\pm\,0.018$ \\
\bottomrule
\end{tabular}%
}
\endgroup
\end{table}
\begin{table}[t]
\centering
\caption{\textbf{Learnt attribute hierarchy for Robobrain task.} For each attribute axis we
report its learned ARD variance component $\tau_a^2$ and gate (share of the total structural
variance $\sum_a\tau_a^2+\tau_{\text{leaf}}^2$; mean $\pm$ std over 3 seeds, round-2 fit),
alongside every bucket and its occurrence over the training pool. The
model learns one $\tau_a^2$ per axis; skill is gated essentially to zero. Leaf residual
$\tau_{\text{leaf}}^2{=}9.6\times10^{-6}$ (gate $43.5\pm3.9\%$) and item noise
$\sigma^2{=}1.2\times10^{-4}$ complete the variance decomposition.}
\label{tab:robobrain-attribute}
\begingroup
\scriptsize
\setlength{\tabcolsep}{4pt}
\renewcommand{\arraystretch}{1.1}
\begin{tabular}{@{}l r c l r@{}}
\toprule
Axis & $\tau_a^2$ & Gate (\%) & Bucket & \% train \\
\midrule
\multirow{8}{*}{Skill}
 & \multirow{8}{*}{$4.3\!\times\!10^{-11}$}
 & \multirow{8}{*}{$0.0\pm0.0$}
 & pick\_grasp      & 37.6 \\
 & & & place\_put       & 25.1 \\
 & & & push\_move       & 12.3 \\
 & & & other\_skill     & 10.7 \\
 & & & open             & 10.1 \\
 & & & close            & \phantom{0}3.1 \\
 & & & rotate\_actuate  & \phantom{0}1.0 \\
 & & & wipe\_fold       & \phantom{0}0.2 \\
\midrule
\multirow{7}{*}{Object}
 & \multirow{7}{*}{$5.9\!\times\!10^{-6}$}
 & \multirow{7}{*}{$25.4\pm5.6$}
 & container            & 40.0 \\
 & & & articulated\_fixture & 21.4 \\
 & & & other\_object        & 12.8 \\
 & & & block\_shape         & 10.1 \\
 & & & utensil\_tool        & \phantom{0}7.2 \\
 & & & deformable           & \phantom{0}5.6 \\
 & & & food                 & \phantom{0}2.9 \\
\midrule
\multirow{19}{*}{Source}
 & \multirow{19}{*}{$6.6\!\times\!10^{-6}$}
 & \multirow{19}{*}{$31.2\pm4.3$}
 & bridge                    & 40.0 \\
 & & & robo\_set                 & 30.3 \\
 & & & dobbe                     & 11.0 \\
 & & & fmb                       & \phantom{0}8.6 \\
 & & & jaco\_play                & \phantom{0}2.6 \\
 & & & berkeley\_autolab\_ur5    & \phantom{0}1.9 \\
 & & & ucsd\_pick\_and\_place    & \phantom{0}1.7 \\
 & & & nyu\_door\_opening        & \phantom{0}1.3 \\
 & & & utokyo\_pr2\_tabletop     & \phantom{0}0.4 \\
 & & & aloha\_mobile             & \phantom{0}0.4 \\
 & & & utokyo\_xarm\_pick\_place & \phantom{0}0.4 \\
 & & & asu\_table\_top           & \phantom{0}0.3 \\
 & & & qut\_dexterous            & \phantom{0}0.3 \\
 & & & dlr\_edan\_shared\_control & \phantom{0}0.2 \\
 & & & plex\_robosuite           & \phantom{0}0.2 \\
 & & & utokyo\_pr2\_fridge       & \phantom{0}0.2 \\
 & & & ucsd\_kitchen             & \phantom{0}0.2 \\
 & & & viola                     & $<$0.1 \\
 & & & conq\_hose                & $<$0.1 \\
\bottomrule
\end{tabular}
\endgroup
\end{table}

\subsection{LIBERO}\label[appendix]{app:libero}
All runs fine-tune $\pi_{0.5}$  initialized from \texttt{pi05\_base}) with batch size $256$ and
AdamW (gradient-norm clip $1.0$, EMA $0.999$) under a warmup--cosine-decay learning-rate
schedule. The reported 3,000 runs comprise warm starting the mixing from $2{,}000$ step checkpoint, and each mixing run consists of $T=1,000$ steps.

Hypergradients are collected once at the step-$1999$ checkpoint (8-GPU sharded, one
forward+backward pass over the $1{,}525$ training clips) and fed to the attribute-anchored
hierarchical Bayesian mixer ($\lambda\!=\!0.25$). The pool holds $1{,}693$ LIBERO
demonstrations. A fixed evaluation pool of $168$ episodes (libero\_spatial
$43$, libero\_object $43$, libero\_goal $44$, libero\_10 $38$) is given zero sampler weight
so it never enters training, leaving $1{,}525$ training clips. The optimization \emph{target}
 is a cross-suite ``cream-cheese'' skill set of $13$ held-out
episodes: $5\times$ \emph{put both the cream cheese box and the butter in the basket}
(libero\_10), $4\times$ \emph{put the cream cheese in the bowl} (libero\_goal), and
$4\times$ \emph{pick up the cream cheese and place it in the basket} (libero\_object).

\textbf{Additional baselines for LIBERO. }
We reference two additional baselines \textsf{Val-HG, HG-group} for this task, referenced in \cref{fig:fm_libero} and Section 7.2 respectively. \textsf{Val-HG} sets the training leaf marginal directly to the held-out validation leaf distribution $p_{\mathrm{val,l}}$ and then applies the same standardized hypergradient mirror-descent tilt unlike \textbf{Val-match}, which freezes $p_{\mathrm{val,l}}$ with no hypergradient tilt. Results on target and transfer task for \textsf{Val-HG} are $0.994\,\pm\,0.008$ and $0.239\,\pm\,0.104$ 
 respectively, showing that it collapses to the target distribution (\cref{tab:libero-pred}).

\textsf{HG-group} is a coarse-granularity ablation of our method: it aggregates the same per-leaf hypergradient influence into $k{=}5$ fixed pool-mass-balanced super-groups and feeds those 5 group-level scores through the identical attribute-anchored mixer. This isolates  the effect of coarseness (5 groups vs 41 leaves) while holding the influence signal and everything else fixed. Results on target and transfer task for \textsf{HG-group} are $0.856\,\pm\,0.052$ and $0.678\,\pm\,0.031$ respectively, showing that the performance of gradient based influence is sub-optimal on coarse groups (\cref{tab:libero-pred}).

\begin{table}[t]
\centering
\caption{\textbf{Learnt attribute hierarchy for LIBERO.}
For each attribute we report its value count, prevalence over
the $1{,}525$ training clips, and how strongly the attribute
prior ($\lambda{=}0.25$) pulls the training marginal toward
the validation target: before (base $p_0$) and after
(prior $p_r$) anchoring.
Overall $\mathrm{TV}(p_r,p_0){=}0.278$.}
\label{tab:libero-attribute}
\begingroup
\setlength{\tabcolsep}{3pt}
\renewcommand{\arraystretch}{1.1}
\resizebox{\columnwidth}{!}{%
\begin{tabular}{@{}lrrrrr@{}}
\toprule
Attribute & \#val & \% occur.
& \shortstack{$\mathrm{KL}(\nu\|\mathrm{base})$}
& \shortstack{$\mathrm{KL}(\nu\|\mathrm{prior})$}
& KL$\downarrow$ \\
\midrule
suite\_family
 & 2 & $100\%$  & $0.693$ & $0.300$ & $57\%$ \\
primitive\_family
 & 4 & $100\%$  & $0.094$ & $0.062$ & $34\%$ \\
goal\_relation
 & 4 & $100\%$  & $0.354$ & $0.088$ & $75\%$ \\
goal\_state
 & 4 & $13.7\%$ & $0.076$ & $0.038$ & $50\%$ \\
goal\_arity
 & 3 & $100\%$  & $0.392$ & $0.168$ & $57\%$ \\
num\_objects
 & 5 & $100\%$  & $1.548$ & $0.632$ & $59\%$ \\
num\_distractors
 & 5 & $100\%$  & $0.926$ & $0.405$ & $56\%$ \\
\bottomrule
\end{tabular}%
}
\endgroup
\end{table}
\begin{figure}
    \centering
    \includegraphics[width=\linewidth]{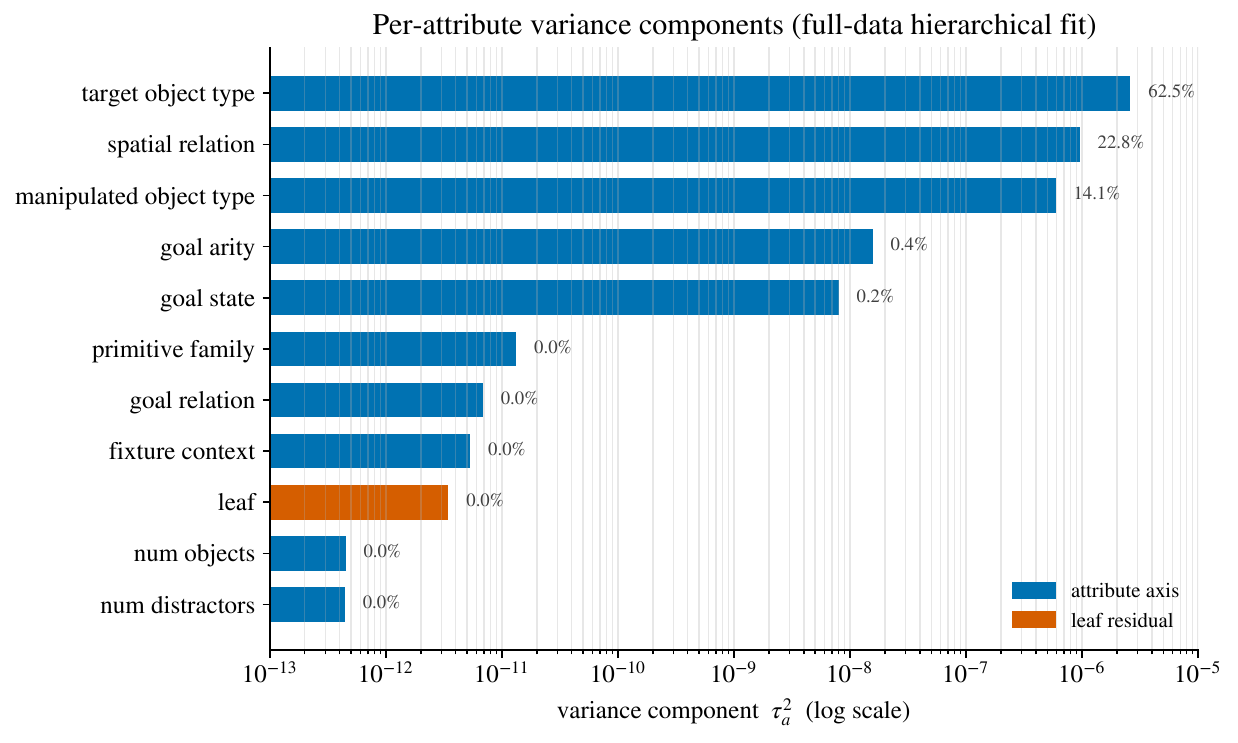}
    \caption{Estimated $\tau_a$ for various attributes in the LIBERO task with respect to $\tau_l$. We observe that \textsf{target object type, spatial relation and manipulated object type} collectively explain majority of the influence. }
    \label{fig:tau-libero}
\end{figure}
\subsection{AV}\label[appendix]{app:exp-av}

\paragraph{Data-mixing pipeline: experimental details.}

Each round of mixing fine-tunes the 2B driving VLM for
\textbf{2{,}000 optimizer steps}, from the previous round's step-2000 policy
checkpoint; round~1 starts from the step-5000 PAI pretrain. The
learning rate follows a \textbf{cosine schedule} with a short linear
warm-up (160 steps in round~1, none in continuation rounds): it rises
to a peak of $\eta_{\max}{=}1{\times}10^{-5}$ and decays to
$0.5\,\eta_{\max}{=}5{\times}10^{-6}$ by the end of the round
(ablation arms use $\eta_{\max}{=}5{\times}10^{-6}$ decaying to~$0$);
weight decay is $0.1$. Between rounds we re-estimate the sampling
mixture by (i) drawing fresh per-clip hypergradients from the current
checkpoint, (ii) refitting the hierarchical Bayesian taxonomy model,
and (iii) converting its posterior into new cell/leaf sampling
weights. The \textbf{39k} pool
($39{,}244$ clips, $1{,}639$ leaves) is mixed for a \textbf{single
round}; the \textbf{194k} pool ($193{,}992$ clips, $14{,}784$ leaves)
is mixed for \textbf{five rounds} ($5{\times}2{,}000{=}10{,}000$
steps), each warm-started from the last. Finetuning uses a
set of \textbf{1{,}600} 
urban clips (intersection/straight, daytime--clear, car-dominated),
evaluated on a set of $2,400$ clips for both reasoning cross-entropy and teacher-forced
trajectory CE for 39k clips and only trajectory CE for 194k clips. A second held-out \emph{ads} panel (2{,}085 clips)
is used as an out-of-panel check (\cref{tab:driving_shift}).

\begin{table}[t]
\centering
\caption{\textbf{Learnt taxonomy variance components, AV task.}
Per-attribute between-group variance $\tau_a^2$ from the deployed
hierarchical Bayesian model
($\sigma^2{=}9.94\times10^{-3}$,
), ordered by $\tau_a^2$.
``Occurrence'' is the share of the training corpus taking each
attribute's most common value. A handful of axes (temporary
changes, participant/road topology) carry essentially all
the explainable signal.}
\label{tab:av_table_attribute}
\begingroup
\setlength{\tabcolsep}{3pt}
\renewcommand{\arraystretch}{1.15}
\resizebox{\columnwidth}{!}{%
\begin{tabular}{@{}lrrr@{}}
\toprule
Taxonomy attribute
& \shortstack{Occurrence\\(modal value)}
& $\tau_a^2$
& $\tau_a^2/\sigma^2$ \\
\midrule
\texttt{temporary\_change\_position}
 & 1.7\% (right)
 & $1.13\times10^{-3}$ & $0.113$ \\
\texttt{participant\_global\_behavior}
 & 62.6\% (go\_straight)
 & $4.60\times10^{-4}$ & $0.046$ \\
\texttt{road\_topology}
 & 83.4\% (straight\_road)
 & $2.12\times10^{-4}$ & $0.021$ \\
\texttt{traffic\_participant\_type}
 & 66.5\% (car)
 & $6.78\times10^{-5}$ & $6.8\times10^{-3}$ \\
\texttt{ego\_global\_behavior}
 & 89.5\% (go\_straight)
 & $4.63\times10^{-5}$ & $4.7\times10^{-3}$ \\
\texttt{lane\_configuration}
 & 47.6\% (two\_lane)
 & $2.95\times10^{-5}$ & $3.0\times10^{-3}$ \\
\texttt{participant\_lateral\_behavior}
 & 70.9\% (keep\_lane)
 & $4.51\times10^{-8}$ & $4.5\times10^{-6}$ \\
\texttt{temporary\_change\_type}
 & 1.5\% (cone)
 & $2.47\times10^{-8}$ & $2.5\times10^{-6}$ \\
\texttt{weather\_type}
 & 88.0\% (clear)
 & $5.82\times10^{-10}$ & $5.9\times10^{-8}$ \\
\texttt{time\_of\_day}
 & 59.2\% (daytime)
 & $1.58\times10^{-10}$ & $1.6\times10^{-8}$ \\
\texttt{weather\_intensity}
 & 12.0\% (light)
 & $5.87\times10^{-11}$ & $5.9\times10^{-9}$ \\
\texttt{ego\_lane\_position}
 & 52.2\% (center\_lane)
 & $1.08\times10^{-11}$ & $1.1\times10^{-9}$ \\
\texttt{traffic\_signs}
 & 15.5\% (traffic\_light)
 & $4.72\times10^{-12}$ & $4.7\times10^{-10}$ \\
\texttt{participant\_longitudinal\_behavior}
 & 62.8\% (constant\_speed)
 & $3.44\times10^{-13}$ & $3.5\times10^{-11}$ \\
\texttt{traffic\_participant\_position}
 & 51.6\% (front)
 & $1.17\times10^{-14}$ & $1.2\times10^{-12}$ \\
\bottomrule
\end{tabular}%
}
\endgroup
\end{table}
\subsection{Extension of results}\label[appendix]
{app:extension}

Below we present an extended ablation and baseline discussion following \cref{sec:exp}. 
\subsubsection{Continuous embedding ablations extended}\label[appendix]{app:extension-embed}
\paragraph{DINOv2 surrogate baseline, LIBERO task.}
We replace our attribute/leaf HBM with a frozen DINOv2 encoder
(\texttt{dinov2-base}, ViT-B/14, $768$-d): each episode is embedded as the
$\ell_2$-normalized mean of $4$ evenly spaced frames, $\phi_e$. A surrogate
$f_\theta(\phi_e)\!\approx\!h_e$ regresses the per-episode hypergradient---an MLP
($[256,64]$, GELU, dropout $0.1$; Adam, $5$-fold out-of-fold, $3$-model ensemble),
or an exact RBF Gaussian process---and the per-leaf influence
$\mu_z=\mathrm{mean}_{e\in z} f_\theta(\phi_e)$ is fed to the \emph{same}
validation-prior mixer ($\lambda{=}0.25$, $\eta{=}0.5$), so only the influence
source changes. 

\cref{tab:budget_ablation} shows the results with budget ablation comparing our approach and this baseline to highlight the validity of our categorical but semantically relevant and efficient representation using leaf space. 

Below we provide extended analysis on this baseline with surrogate model ablation with the AV task, where the dimension $d=1,024$, as a consequence, with different surrogate model choices, the baseline performs quite poorly at predicting the hypergradient from limited data. (\cref{tab:dino-surrogate}) further validate that regardless of surrogate choice, off the shelf embeddings are not as useful in scenario representation. 

\paragraph{Surrogate model ablation for AV task.}
We compare three regressors against a
predict-the-mean baseline:
\begin{itemize}
  \item \textbf{Ridge+PCA}: \texttt{StandardScaler} $\to$ PCA (retain $95\%$
        variance) $\to$ ridge regression, with the ridge penalty
        $\alpha\!\in\!\{1,10,10^2,10^3,10^4\}$ chosen by inner $5$-fold CV.
  \item \textbf{GBR}: histogram gradient boosting
        (\texttt{max\_depth}$=3$, lr $=0.05$, $400$ trees, $L_2=1$).
  \item \textbf{MLP}: \texttt{StandardScaler}$\to$PCA$\to$MLP (ReLU, Adam, early
        stopping on a $10\%$ internal split; inner-CV over
        hidden sizes $\{(128),(256,64)\}$ and $\alpha\!\in\!\{10^{-3},10^{-1}\}$).
\end{itemize}
All metrics are \emph{out-of-fold} ($5$-fold CV) and reported as mean$\pm$std
across the three seeds.

\paragraph{Result (null).}
No regressor beats the mean baseline: the DINOv2 embedding carries essentially
no linear or nonlinear signal about $|h_i|$ (\cref{tab:dino-surrogate}).
The best model (GBR) reaches only $\rho\!\approx\!0.08$; the MLP overfits
catastrophically ($R^2\!\approx\!-25$ on $|h_i|$). We conclude that a clip's
influence is \emph{not} reducible to a cheap appearance surrogate, which
motivates the explicit hypergradient computation used by our method.
\begin{table}[t]
\centering
\caption{DINOv2$\to$influence surrogate, out-of-fold $5$-fold CV
(mean$\pm$std over 3 seeds). No model exceeds the predict-the-mean
baseline; $R^2\!\le\!0$ throughout and rank correlation
$\rho\!\approx\!0$.}
\label{tab:dino-surrogate}
\begingroup
\setlength{\tabcolsep}{3pt}
\renewcommand{\arraystretch}{1.1}
\resizebox{\columnwidth}{!}{%
\begin{tabular}{@{}llccc@{}}
\toprule
Target & Model & $R^2$ & Pearson $r$ & Spearman $\rho$ \\
\midrule
\multirow{4}{*}{$|h_i|$}
 & Baseline (mean)
 & $-0.002\pm0.002$ & $-0.055\pm0.032$ & $-0.031\pm0.018$ \\
 & Ridge+PCA
 & $-0.013\pm0.005$ & $\phantom{-}0.006\pm0.017$ & $\phantom{-}0.008\pm0.010$ \\
 & GBR
 & $-0.083\pm0.014$ & $\phantom{-}0.092\pm0.011$ & $\phantom{-}0.082\pm0.029$ \\
 & MLP
 & $-24.96\pm6.67$ & $-0.045\pm0.020$ & $-0.028\pm0.032$ \\
\midrule
\multirow{4}{*}{$\log|h_i|$}
 & Baseline (mean)
 & $-0.001\pm0.000$ & $-0.051\pm0.007$ & $-0.029\pm0.022$ \\
 & Ridge+PCA
 & $-0.015\pm0.007$ & $-0.002\pm0.028$ & $-0.008\pm0.009$ \\
 & GBR
 & $-0.118\pm0.037$ & $\phantom{-}0.034\pm0.047$ & $\phantom{-}0.005\pm0.013$ \\
 & MLP
 & $-0.435\pm0.030$ & $-0.020\pm0.035$ & $-0.007\pm0.023$ \\
\bottomrule
\end{tabular}%
}
\endgroup
\end{table}

\begin{table}[t]
\centering
\caption{\textbf{Leaf-wise predictive accuracy of influence.}
Held-out (GroupKFold-by-leaf, 5 folds) prediction of per-leaf
influence $h$, mean\,$\pm$\,std over 3 seeds.
MSE/RMSE lower is better; $R^2$/Spearman $\rho$ higher is better.
Only our hierarchical Bayesian model beats the predict-the-mean
null; DINOv2 appearance embeddings do worse.}
\label{tab:hbm_vs_dino}
\begingroup
\setlength{\tabcolsep}{3pt}
\renewcommand{\arraystretch}{1.1}
\resizebox{\columnwidth}{!}{%
\begin{tabular}{@{}lcccc@{}}
\toprule
Method & \shortstack{MSE\\($\times10^{-3}$)}
& RMSE & $R^2$ & Spearman $\rho$ \\
\midrule
Predict-the-mean (null)
 & $8.55 \pm 1.48$ & $0.0921$
 & $-0.004 \pm 0.001$ & $-0.070$ \\
DINOv2 + ridge (leaf-mean)
 & $9.11 \pm 2.21$ & $0.0947$
 & $-0.017 \pm 0.008$ & $-0.034$ \\
\textbf{HBM (ours)}
 & $\mathbf{8.44 \pm 1.47}$ & $\mathbf{0.0915}$
 & $\mathbf{+0.008 \pm 0.012}$ & $\mathbf{+0.062}$ \\
\bottomrule
\end{tabular}%
}
\endgroup
\end{table}

\subsubsection{Scaling laws with data mixing}\label[appendix]{app:extension-scaling-law}
\paragraph{MOSAIC baseline, LIBERO task.}
Following MOSAIC's \citep{dimlioglu2026scaling} scaling-aware selection, we cluster the training pool into
$M{=}6$ semantic domains by $k$-means on instruction TF--IDF features, and set a
per-episode importance from the warmup model's BC loss. For each cluster we fit a
saturating-exponential scaling law $\Delta U_c(n)=a_c\big(1-e^{-n/\tau_c}\big)$ from
pilot runs that boost that cluster's share and warm-resume $2000\!\to\!2500$,
measuring the held-out validation utility along the checkpoint trajectory. The final
mixing budget is then allocated by marginal gain, capped to the pilot-measured range
(no extrapolation), and the model is trained $2000\!\to\!3000$ on the resulting
mixture; within each cluster, episodes are tilted by their importance. \cref{tab:mosaic} compares the results, where MOSAIC needs 10 $\times$ as much compute time to surpass our method in GPU hours, which is also 6.5 $\times$ the GPU hours needed for a single stage of data mixing with $2,000$ steps. 

\begin{table}[t]
\centering
\caption{\textbf{Additional baselines, LIBERO task.}
Success rate on the cream-cheese target (on-target, 3 held-out
tasks) and the transfer set, at 3k steps (skew-rare regime).
Mean~$\pm$~std over 3 seeds. ``Probe GPU-h'' is the per-seed
decision cost; compute-matched MOSAIC caps its probing near ours.}
\label{tab:mosaic}
\resizebox{\columnwidth}{!}{%
\begin{tabular}{@{}lccc@{}}
\toprule
Method & Probe GPU-h & On-target & Transfer \\
\midrule
Ours (attr)
& $4.2$
& $0.956 \pm 0.021$
& $\mathbf{0.722 \pm 0.042}$ \\
MOSAIC (full budget)
& $48.9$
& $\mathbf{1.000 \pm 0.000}$
& $0.650 \pm 0.068$ \\
MOSAIC (compute-matched)
& $\sim 7$
& $0.961 \pm 0.028$
& $0.672 \pm 0.075$ \\
LLM influence 
& - & $0.922  \pm 0.028$
& $0.672 \pm 0.042$ \\
\bottomrule
\end{tabular}%
}
\end{table}

\subsubsection{VLM ablation}\label[appendix]{app:extension-vlm-ablation}

To test whether our conclusions hinge on the specific hand-authored
scenario taxonomy, we ran a two-part VLM-annotation ablation
(\cref{tab:vlm_annotation_ablation}) on the AV task.
First, we gave two independent frontier models (\textsf{GPT-6-astra} and
\textsf{Gemini-4-argon}) the same neutral design prompt and found that both
independently rediscover $14$ of our $17$ axes
($+2$ partial for GPT), indicating the taxonomy is not idiosyncratic.
Second, we re-annotated all hypergradient clips with the largest
alternative taxonomy (\textsf{GPT-6-astra}, $37$ attributes) and re-fit the
hierarchical Bayesian model. 

Despite the $37$ axes,
the model assigns material variance ($\tau_a^2/\sigma^2 > 10^{-4}$) to
only $9$ of them, which are all semantic duplicates of axes we already use, and
drives the remaining attributes to the noise floor, while the overall
residual variance is essentially unchanged ($\sigma^2{=}0.662$ vs.\
$0.686$ for ours). 

We also perform a planted controls validate the test. A random
axis is added, which collapses to $\tau^2/\sigma^2{=}1.8\times10^{-16}$ (correctly
flagged irrelevant). Together these results show that the method
is robust to \emph{who} designs the annotation taxonomy and \emph{how}
fine-grained it is: given a redundant or noisy axis set, the HBM
automatically identifies and discounts the irrelevant structure rather
than being misled by it.

\begin{table}[t]
\centering
\caption{\textbf{VLM annotation / taxonomy-sensitivity ablation with AV task.}
Two independent frontier models, given the same neutral design
prompt, propose their own driving taxonomies. We measure how much
of our 17-axis taxonomy they recover, then re-annotate the clips
with the alternative taxonomy and re-fit the HBM \cref{eq:hierarchical_leaf_model}.
``Material axes'' = axes with $\tau_a^2/\sigma^2 > 10^{-4}$.
Planted controls validate the test: a random axis collapses to
the noise floor.}  
% and an exact duplicate recovers its source value.}
\label{tab:vlm_annotation_ablation}
\begingroup
\setlength{\tabcolsep}{3pt}
\renewcommand{\arraystretch}{1.15}
\resizebox{\columnwidth}{!}{%
\begin{tabular}{@{}lccccc@{}}
\toprule
Taxonomy
& \#attr.
& \shortstack{Recovers our\\17 axes}
& \shortstack{Material axes\\
  ($\tau^2/\sigma^2{>}10^{-4}$)}
& $\sigma^2$
& $-\mathrm{REML}$ \\
\midrule
Ours (authored)
 & 15$^{\dagger}$ & ---
 & 4 & $0.686$ & $399.5$ \\
GPT-6-astra
 & 37 & 14 full $+$ 2 part.
 & 9 & $0.662$ & $387.8$ \\
Gemini-4-argon
 & 16 & 14 full $+$ 0 part.
 & ---$^{\ddagger}$ & --- & --- \\
\midrule
\multicolumn{6}{@{}l@{}}{%
  \emph{Planted controls (GPT-6-astra refit):}} \\
\multicolumn{2}{@{}l}{\quad Random axis \texttt{noise5}}
 & \multicolumn{4}{l@{}}{%
   $\tau^2/\sigma^2=1.8\times10^{-16}$} \\
\multicolumn{6}{@{}l@{}}{%
  \quad Noise floor; correctly flagged irrelevant.} \\
% \addlinespace[2pt]
% \multicolumn{2}{@{}l}{\quad \texttt{duplicate (junction\_type)}}
%  & \multicolumn{4}{l@{}}{%
%    $\tau^2/\sigma^2=1.6\times10^{-12}$} \\
% \multicolumn{6}{@{}l@{}}{%
%   \quad Matches source value; redundancy correctly detected.} \\
\bottomrule
\end{tabular}%
}
\endgroup

\vspace{2pt}
\begin{minipage}{\columnwidth}
\footnotesize
$^{\dagger}$15 leaf axes; 2 of 17 dropped:
\texttt{road\_markers}, \texttt{ego\_vehicle\_type}.
\par
$^{\ddagger}$Gemini used for the convergence check only;
HBM refit run on GPT-6-astra labels.
\end{minipage}
\end{table}

\subsubsection{LLM based influence prediction}\label[appendix]{app:extension-llm}

As a learning-free, prior knowledge baseline we ask whether a frontier LLM can predict per-example training influence directly from language and metadata, in place of our measured hypergradient (HG) signal. We prompt two models (\textsf{GPT-6-astra} and \textsf{Claude-opus-5-5}) to assign each training item an influence score in $[-3,3]$ for the cream-cheese validation task, under three context conditions of increasing structure: 
\begin{itemize}
    \item \textbf{Clip direct} (instruction text only)
    \item \textbf{Clip struct} (instruction + the transferable/identity attribute taxonomy
    \item \textbf{Leaf struct} (the same but scored at the leaf task-type level)
\end{itemize}
Scores are cached per (model, condition) and reused across seeds since they depend only on the fixed data description, making the baseline essentially free (~\$1 of gateway inference total). We evaluate agreement of predicted influence with hypergradient via per-leaf and per-clip Spearman $\rho$, top-10 leaf overlap, and the total variation between the LLM-induced and HG training mixtures. 

\textbf{Results.} Agreement is weak across the board: leaf-level $\rho$ peaks at $0.37$ (\textsf{GPT-6-astra}, Leaf struct) (\cref{tab:llm_ablation}). This indicates that LLM priors capture only coarse semantic relevance, not the actual influence geometry. We then take the single best-correlating configuration (\textsf{GPT-6-astra}, Leaf struct), convert its scores into a training mixture, and train/evaluate it end-to-end. It reaches $92.2\pm2.8\%$ on-target and $67.2\pm4.2\%$ transfer success (\cref{tab:mosaic}). This is above the naive Static/DynaMiCS/Source baselines ($\sim$88\%) but below Clip-mixing (95.0\%) and our method (95.6\%). The LLM baseline is thus a useful but clearly inferior proxy: cheap and structure-aware, yet unable to recover the fine-grained, measured influence that drives our gains.

\begin{table}[t]
\centering
\caption{\textbf{LLM-baseline ablations, LIBERO.}
Agreement between LLM-predicted influence and our
hypergradient (HG) signal, mean $\pm$ pstdev over 3 seeds.
Leaf $\rho$ is the primary metric (Spearman over leaves).}
\label{tab:llm_ablation}
\setlength{\tabcolsep}{3pt}
\renewcommand{\arraystretch}{1.1}
\resizebox{\columnwidth}{!}{%
\begin{tabular}{@{}llccccc@{}}
\toprule
Model & Condition & Leaf $\rho$ & Clip $\rho$
& Clip Pear. & Top-10 & TV(mix,HG)$\downarrow$ \\
\midrule
\multirow{3}{*}{Claude-opus-5-5}
 & clip-direct
 & $0.339{\pm}0.015$ & $0.231{\pm}0.010$
 & $0.373{\pm}0.003$ & $5.3/10$ & $0.148{\pm}0.010$ \\
 & clip-struct
 & $0.325{\pm}0.014$ & $0.252{\pm}0.011$
 & $0.371{\pm}0.007$ & $5.7/10$ & $0.147{\pm}0.009$ \\
 & leaf-struct
 & $0.337{\pm}0.020$ & $0.241{\pm}0.008$
 & $0.357{\pm}0.012$ & $4.7/10$ & $0.150{\pm}0.003$ \\
\midrule
\multirow{3}{*}{GPT-6-astra}
 & clip-direct
 & $0.326{\pm}0.009$ & $0.232{\pm}0.007$
 & $0.346{\pm}0.007$ & $4.3/10$ & $0.161{\pm}0.005$ \\
 & clip-struct
 & $0.348{\pm}0.028$ & $0.237{\pm}0.010$
 & $0.279{\pm}0.013$ & $4.3/10$ & $0.170{\pm}0.003$ \\
 & \textbf{leaf-struct}
 & $\mathbf{0.367{\pm}0.027}$ & $\mathbf{0.257{\pm}0.010}$
 & $0.286{\pm}0.013$ & $4.3/10$ & $0.164{\pm}0.004$ \\
\bottomrule
\end{tabular}%
}
\end{table}

\subsubsection{Scenario robustness for LIBERO}\label[appendix]{app:extension-robustness}
In addition to performance on transfer task, we also conduct a robustness test on the target val task to check for overfitting/memorization of tasks with different baselines. Here, we randomize the two objects' (target:black bowl and manipulated:cream cheese) initial position $(x,y)$ by radius $\{0,2\}$ cm, 4 trials each. \cref{fig:cc-robust} shows the success rate under perturbations compared against transfer task success rate on the same 3 seed evaluation, shown as a violin plot distribution, clearly highlighting the overfitting of \textsf{Val-match} and \textsf{Val-HG} that \textsf{VALID} overcomes.

\subsubsection{Fine-grained evaluation}\label[appendix]{app:extension-finegrained}

\begin{figure}
    \centering
    \includegraphics[width=\linewidth]{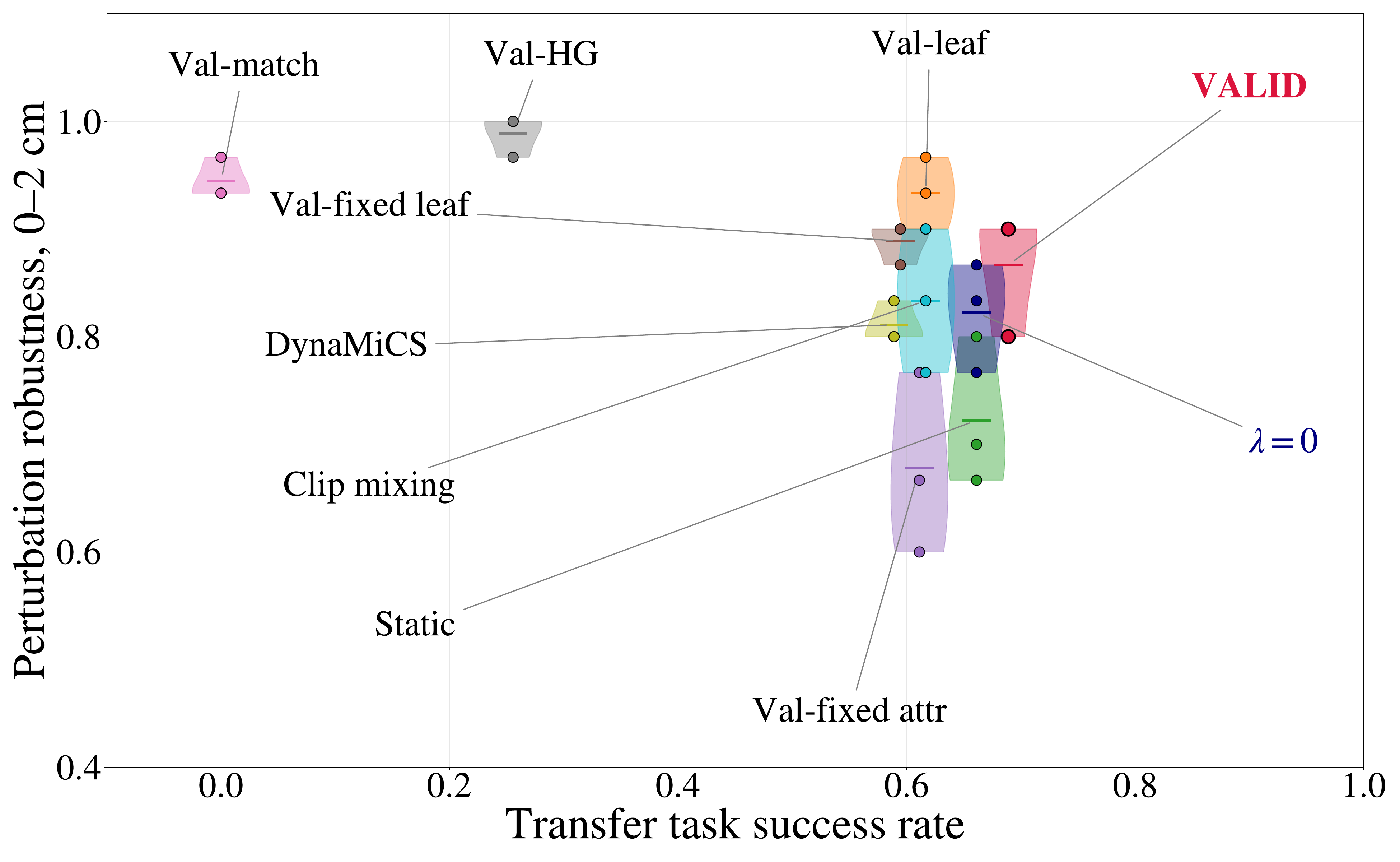}
    \caption{\textbf{Robustness and generalization baseline comparison for LIBERO.} Violin plots featuring success rate for the robustness to object initial position perturbation and transfer success rate.}
    \label{fig:cc-robust}
\end{figure}

\cref{tab:driving_shift,tab:robobrain-uniform,fig:cc-robust} show the evaluations for Robobrain, LIBERO and AV tasks for a secondary evaluation dataset besides the one used for finetuning. The results show that the superior performance for \textsf{VALID} does not come at the cost of generalizability to the nominal performance.  
\begin{table}
\centering
\caption{\textbf{Baseline comparison, AV task (distribution-shift validation).} Mean $\pm$ std over three seeds. bold: best baseline.}
\label{tab:driving_shift}
\scriptsize
\setlength{\tabcolsep}{2.5pt}
\renewcommand{\arraystretch}{1.15}
\resizebox{\columnwidth}{!}{%
\begin{tabular}{@{}lcc@{}}
\toprule
Method & Reason.\ CE $\downarrow$ & Traj.\ CE $\downarrow$ \\
\midrule
\textbf{Ours} & $\mathbf{0.521\,\pm\,0.002}$ & $\mathbf{1.355\,\pm\,0.004}$ \\
Val-attr & $0.540\,\pm\,0.024$ & $1.360\,\pm\,0.005$ \\
$\lambda=0$ & $0.532\,\pm\,0.005$ & $1.356\,\pm\,0.005$ \\
Static & $0.568\,\pm\,0.001$ & $1.360\,\pm\,0.004$ \\
Source mixing & $0.539\,\pm\,0.004$ & $1.357\,\pm\,0.004$ \\
Val-fixed (attr.) & $0.523\,\pm\,0.002$ & $1.359\,\pm\,0.000$ \\
Val-fixed (leaf) & $0.524\,\pm\,0.001$ & $1.358\,\pm\,0.000$ \\
Val-match & $0.653\,\pm\,0.004$ & $1.445\,\pm\,0.002$ \\
DynaMiCS & $0.793\,\pm\,0.024$ & $1.399\,\pm\,0.008$ \\
\bottomrule
\end{tabular}%
}
\end{table}

\begin{figure}
    \centering
    \includegraphics[width=\linewidth]{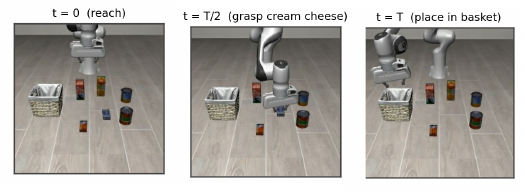}
    \caption{Example of a task in LIBERO that does not receive any hypergradients at $B=200$ but is effectively upweighted using the HBM prediction, leading to a succesful rollout.}
    \label{fig:budget-libero}
\end{figure}

\begin{figure*}[t]
    \centering
    \includegraphics[width=\linewidth]{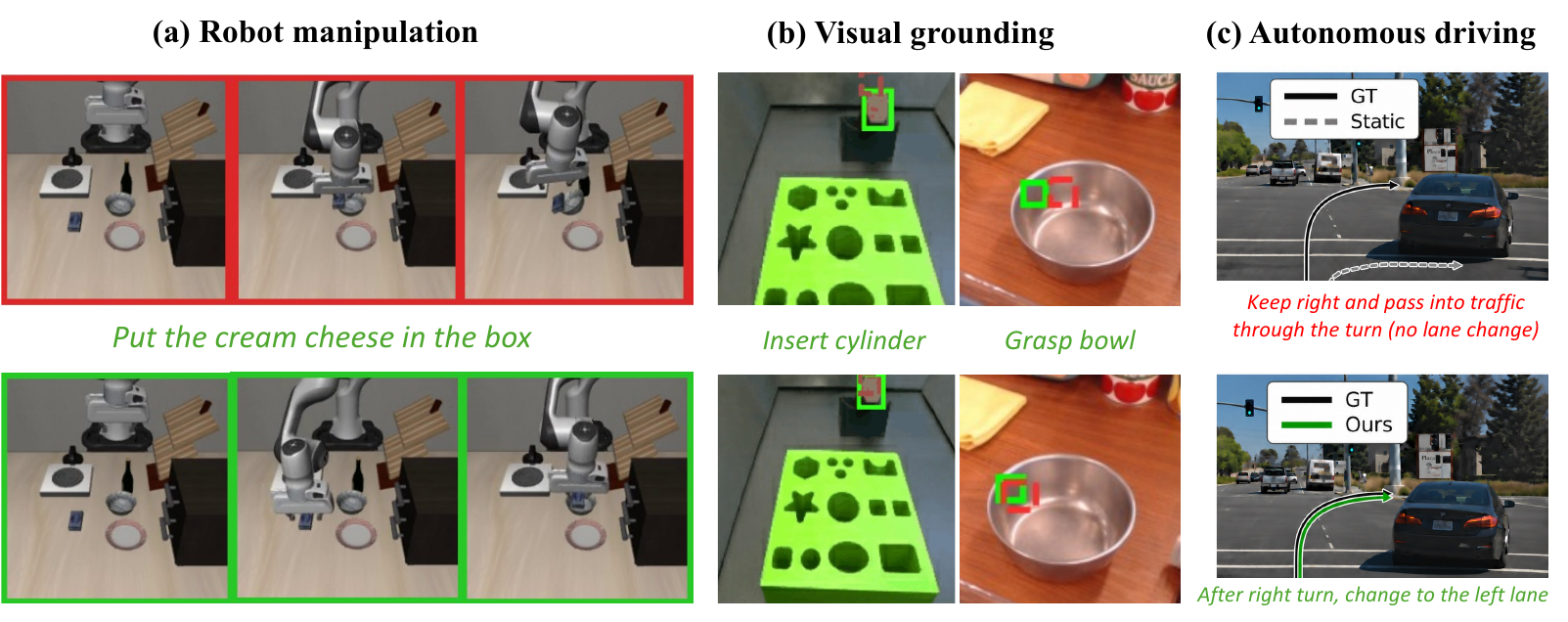}
    \caption{Example of tasks from all three setups, top row shows unsuccessful rollouts with nominal training, bottom row shows succesful results recovered by our method.}
    \label{fig:demo}
\end{figure*}

\begin{figure*}[t]
\centering
\begin{minipage}{0.97\textwidth}
\begin{framed}
\begin{Verbatim}[
  fontsize=\scriptsize,
  breaklines=true,
  breakanywhere=true,
  commandchars=\\\{\}
]
SYSTEM

You are helping curate the training mixture for an
imitation-learning robot manipulation policy (pi0.5)
on LIBERO. Predict each training leaf's influence on
success on the validation task.

Score convention:
POSITIVE = UPSAMPLE; expected to improve validation success.
NEGATIVE = DOWNSAMPLE; expected to be neutral, distracting,
or harmful.
Use a roughly standardized scale in [-3, 3], with 0
indicating no effect. Spread your scores.

VALIDATION TASK: cream cheese

Validation leaves:
  "<validation instruction>" [suite=<suite>]
  ... repeat for every validation leaf ...

Validation attribute marginals:
  <attribute>: {<value>: <fraction>, ...}

TRAINING-DATA STRUCTURE

Transferable attributes:
  suite_family, primitive_family, goal_relation,
  goal_state, goal_arity, num_objects, num_distractors

Task-identity attributes (weak transfer signal):
  manipulated_object_type, target_object_type,
  fixture_context, spatial_relation

Allowed values:
  <attribute>: [<values>]
  ... repeat for every attribute ...

Training leaves:
  <leaf_id> (n_clips=<n>, suite=<suite>):
  <attribute>=<value>, ... |
  obj=<manipulated_object_type>-><target_object_type>
  ... repeat for all leaves ...

Explicitly use the attribute taxonomy and the
leaf/validation structure. Judge transfer through
primitives, relations, objects, arity, and distractors,
rather than surface wording alone.

Respond with STRICT JSON only, with exactly one entry
per provided item ID:
{"scores":[{"id":<int>,"score":<float>}, ...]}

USER

Score the influence of each of the following training
leaves on the validation task. Provide one score per ID.

id=<id>: "<instruction>" | suite=<suite> | n_clips=<n> |
primitive_family=<value>, goal_relation=<value>,
goal_state=<value>, goal_arity=<value>,
num_objects=<value>, num_distractors=<value> |
obj=<manipulated_object_type>-><target_object_type>

... repeat for all IDs ...
\end{Verbatim}
\end{framed}
\end{minipage}
\caption{\textbf{LLM influence-scoring prompt template for LLM ablation}, \cref{app:extension-llm} for \textbf{Leaf struct}, \textbf{Clip struct} uses a similar prompt.
Placeholders are populated with validation tasks,
attribute marginals, taxonomy values, and training-leaf
metadata. Repeated entries are abbreviated for readability.
Positive scores indicate upsampling; negative scores
indicate downsampling.}
\label{fig:llm-influence-prompt}
\end{figure*}

\begin{figure*}[t]
\centering
\begin{minipage}{0.97\textwidth}
\begin{framed}
\begin{Verbatim}[
  fontsize=\scriptsize,
  breaklines=true,
  breakanywhere=true
]
================================ SYSTEM ================================
You are helping curate the training mixture for an imitation-learning robot manipulation policy (pi0.5) on the LIBERO benchmark. We will UP- or DOWN-weight training demonstrations ('clips') to maximize success on a specific VALIDATION task. Your job: predict each item's INFLUENCE on validation performance.

Output an influence score per item where POSITIVE means the item should be UPSAMPLED (training more on it is expected to IMPROVE the validation task), and NEGATIVE means it should be DOWNSAMPLED (neutral/distracting/harmful). Use a roughly standardized scale in [-3, 3] (0 = no effect). Spread your scores; do not give everything the same value.

VALIDATION TASK (the target we want the policy to succeed at): the 'cream cheese' skill. Validation leaves (task types):
  - "{val_instruction_1}"  [suite={suite}]
  - "{val_instruction_2}"  [suite={suite}]
  - ... (one line per validation leaf) ...
Transferable-attribute marginals of the validation set (nu_val):
  suite_family: {value: fraction, ...}
  primitive_family: {value: fraction, ...}
  goal_relation: {value: fraction, ...}
  goal_state: {value: fraction, ...}
  goal_arity: {value: fraction, ...}
  num_objects: {value: fraction, ...}
  num_distractors: {value: fraction, ...}

Judge influence from the clip's instruction and your understanding of the validation task. (No extra structural metadata is provided.)

Respond with STRICT JSON only, no prose, no code fences: {"scores":[{"id":<int>,"score":<float>}, ...]} with exactly one entry per item id provided.

================================= USER =================================
Score the INFLUENCE of each of the following {N} TRAINING CLIPS (demonstrations) on the validation task. One score per clip id.

id=0: "{instruction}" | suite={suite}
id=1: "{instruction}" | suite={suite}
... (one line per clip in the batch; clips batched 80 per call) ...
\end{Verbatim}
\end{framed}
\end{minipage}
\caption{\textbf{LLM influence-scoring prompt template for LLM ablation}, \cref{app:extension-llm} for \textbf{Clip direct}.
Clips are scored in batches of
80. Positive scores indicate upsampling; negative scores
indicate downsampling.}
\label{fig:llm-clip-prompt}
\end{figure*}

\begin{figure*}[t]
\centering
\begin{minipage}{0.97\textwidth}
\begin{framed}
\begin{Verbatim}[
  fontsize=\scriptsize,
  breaklines=true,
  breakanywhere=true
]
You are helping design a taxonomy for an autonomous-driving dataset.

Context: We have a large corpus of short driving clips, each a few seconds of video from an ego-vehicle's forward-facing camera(s). We want to characterize every clip with a set of CATEGORICAL ATTRIBUTES (axes). Each attribute has a small, fixed, mutually-exclusive controlled vocabulary of discrete values. The unique combination of one value per attribute defines a "scenario type". These scenario types are used to measure dataset coverage and to reweight training data for a driving vision-language model that must reason about the scene and predict the ego trajectory.

Your task: Propose the set of attributes (axes) that best characterizes a driving clip for this purpose.

Requirements for each attribute:
- Categorical, with a closed vocabulary of discrete values (list them).
- Objectively determinable by a human or a VLM looking at a few camera frames.
- Relevant to driving behavior, scene understanding, or trajectory decisions.
- Axes should be as independent (non-redundant) as possible.

Cover the aspects you consider most important (e.g. the ego vehicle, other road users, road/lane geometry, controls and signage, environment, temporary changes) but decide for yourself what matters.

Output ONLY valid JSON of the form:
{
  "attributes": [
    {"name": "<snake_case_name>", "description": "<one line>", "values": ["<v1>", "<v2>"]}
  ]
}
Do not include any attribute you would not actually label. Aim for a complete but non-redundant set.
\end{Verbatim}
\end{framed}
\end{minipage}
\caption{\textbf{Driving-attribute discovery prompt.}
The prompt requests categorical attributes and their
controlled vocabularies for characterizing driving
scenarios.}
\label{fig:driving-taxonomy-prompt}
\end{figure*}

\begin{figure*}[t]
\centering
\begin{minipage}{0.97\textwidth}
\begin{framed}
\begin{Verbatim}[
  fontsize=\scriptsize,
  breaklines=true,
  breakanywhere=true
]
========================= SYSTEM =========================
You are an autonomous-driving scenario annotator.

Given a driving scenario consisting of one or more temporally ordered images/video frames, identify the semantic properties of the scene along the categorization axes below.

Important rules:
1. Base labels only on evidence visible in the provided scenario.
2. Do not hallucinate unavailable information.
3. If an attribute cannot be reliably determined, output "unknown".
4. A category may be multi-label when multiple elements are simultaneously present.
5. Prefer semantic driving interpretation over superficial appearance.
6. Use the same vocabulary consistently across all scenarios.
7. Distinguish ego-vehicle behavior from behavior of other traffic participants.
8. Use temporal context when determining maneuvers and participant behavior.

Categorization axes:

1. road_topology
   Examples:
   - intersection
   - roundabout
   - t_junction
   - straight_road
   - curved_road
   - highway
   - ramp
   - merge
   - split
   - unknown

...

ego_global_behavior
   Examples:
   - go_straight
   - turn_left
   - turn_right
   - u_turn
   - lane_change_left
   - lane_change_right
   - merge
   - yield
   - stop
   - unknown

For every categorization axis also provide:
- confidence: float in [0,1]
- evidence: one concise phrase describing the visual/temporal evidence

Return exactly:

{
  "scenario_id": "<id>",
  "labels": {
    "road_topology": {
      "value": ["..."],
      "confidence": 0.0,
      "evidence": "..."
    },
    ...
    "ego_global_behavior": {...}
  }
}

Even for single-valued attributes, represent "value" as a list so downstream processing has a uniform schema.

========================= USER =========================
Scenario id: {sid}. The images are temporally ordered frames from the ego vehicle's forward-facing camera(s).
Annotate this scenario along all axes and return exactly the JSON object specified by the schema. Critical output rules:
- Use the exact lowercase snake_case axis keys (e.g. road_topology, traffic_participant_type). Do not rename, space-separate, or title-case keys.
- For each axis, SELECT ONLY the value(s) actually observed in THIS scene. Do NOT list all the example options. The example lists are the allowed vocabulary, not the answer.
- Single-valued axes must have exactly one value; only multi-label axes may have more than one, and only for elements truly present (typically 1-3). Never copy the whole example list. If a category has none present, use its 'none'/'none_visible'/'no_visible_marking' value; if it cannot be determined, use ["unknown"].
- confidence is YOUR certainty in [0,1] for that axis; do NOT copy the 0.0 placeholder. evidence is one short phrase describing what you actually see (not a list of the options).
- Output only the JSON object, no prose, no markdown.
\end{Verbatim}
\end{framed}
\end{minipage}
\caption{\textbf{Driving-scenario annotation prompt.}
Intermediate attributes and their schema entries are
omitted for brevity; the full prompt contains all axes. Multi-valued axes are allowed while annotating but only the top value for each attribute is retained in post-processing. }
\label{fig:driving-annotation-prompt}
\end{figure*}